\documentclass[12pt]{article}
    
\usepackage{setspace}
\usepackage{PRIMEarxiv}
\usepackage{listings}

\usepackage{xcolor}
\definecolor{codegreen}{rgb}{0,0.6,0}
\definecolor{codegray}{rgb}{0.5,0.5,0.5}
\definecolor{codepurple}{rgb}{0.58,0,0.82}
\definecolor{backcolour}{rgb}{0.95,0.95,0.92}
\lstdefinestyle{mystyle}{
    backgroundcolor=\color{backcolour},
    commentstyle=\color{codegreen},
    keywordstyle=\color{black},
    numberstyle=\tiny\color{codegray},
    stringstyle=\color{codepurple},
    basicstyle=\ttfamily\scriptsize,
    breakatwhitespace=false,         
    breaklines=true,                 
    captionpos=b,                    
    keepspaces=true,                 
    numbers=left,                    
    numbersep=5pt,                  
    showspaces=false,                
    showstringspaces=false,
    showtabs=false,                  
    tabsize=2
}
\usepackage[utf8]{inputenc}
\usepackage[T1]{fontenc}
\usepackage{hyperref}
\usepackage{url}
\usepackage{booktabs}
\usepackage{amsfonts}
\usepackage{nicefrac}
\usepackage{subcaption}
\usepackage{microtype}
\usepackage{lipsum}
\usepackage{fancyhdr}
\usepackage{graphicx}
\graphicspath{{media/}}
\usepackage{natbib}
\usepackage{amsmath}

\usepackage{tikz}
\usetikzlibrary{positioning,fit,arrows.meta,backgrounds,calc}
\usepackage{color}

\newcommand{\bs}[1]{\boldsymbol{#1}}

\title{Robust LSTM Forecasting through Iterative Outlier Cleaning %\thanks{\textit{\underline{Citation}}: 
}

\author{
 Mika Sipilä \\
  Department of Mathematics and Statistics\\ University of Jyv\"askyl\"a\\ 
  Finland\\
  \texttt{mika.e.sipila@jyu.fi} \\
   \And
  Christophe Croux \\
  Faculty of Economics and Business\\ KU Leuven\\
  Belgium\\
  \texttt{christophe.croux@kuleuven.be} \\
   \AND
  Klaus Nordhausen \\
  Department of Mathematics and Statistics\\ University of Helsinki\\ 
  Finland\\
  \texttt{klaus.nordhausen@helsinki.fi} \\
   \And
  Sara Taskinen \\
  Department of Mathematics and Statistics\\ University of Jyv\"askyl\"a\\ 
  Finland\\
  \texttt{sara.l.taskinen@jyu.fi} \\
}

\begin{document}
\maketitle

\begin{abstract}
Long short-term memory (LSTM) networks are widely used for time series forecasting, but outliers can severely degrade their performance by distorting data standardization, influencing parameter estimation, and propagating through the input windows used for prediction. We propose a robust LSTM (robLSTM) that combines median-based standardization, the Huber loss, and iterative cleaning of the observed series using one-step-ahead predictions. The cleaning relies on a redescending Hampel function and is alternated with model training. Extensive simulations with stationary and nonstationary series show that robLSTM substantially improves forecast accuracy under additive contamination, especially when outliers occur close to the forecast origin, while matching a standard LSTM on uncontaminated data. An application to electricity load data confirms these findings and shows that the same robustification applies to gated recurrent units and temporal convolutional networks. We also study robLSTM for outlier detection, obtaining strong results for point outliers but less favorable results for persistent pattern outliers. Both the simulations and the real-data application reveal limitations under heavy-tailed innovations and sudden level shifts, where cleaning may remove genuine information. Overall, the approach offers a simple, computationally feasible way to make neural time series forecasts resistant to additive outliers.
\end{abstract}


\section{Introduction}
\label{sec:intro} 

Forecasting future values of a time series is one of the central tasks in data analysis, with applications ranging from energy demand and sensor monitoring to finance and economics. For a long time the field has been dominated by classical parametric models, of which the autoregressive integrated moving average (ARIMA) family \citep{box2015time} is the most widely used. During the last decade, however, deep learning approaches have become a standard tool for sequential prediction (see, e.g., \citealp{Hewamalage2021, LimZohren2021}), and the long short-term memory network \citep[LSTM,][]{HochreiterSchmidhuber1997} is probably still the most popular of them. Unlike ARIMA models, an LSTM makes no explicit assumptions about stationarity, linearity or the order of the dependence, but learns the temporal dynamics directly from the data through a gated recurrent state. This flexibility makes LSTM models attractive when the data generating process changes over time, and a large empirical literature compares them with ARIMA type benchmarks (see, e.g., \citealp{SiamiNaminiTavakoliSiamiNamini2018, Ma2020}).

Real time series are, however, rarely clean. Measurement errors, faulty sensors, transmission problems and one-off external events regularly produce observations which are inconsistent with the bulk of the data. Such outliers are a classical concern in time series analysis, and robust alternatives to the standard estimators have been developed in particular for linear models, for example robust ARIMA estimation \citep{chang1988estimation, MulerPenaYohai2009} and robust exponential and Holt-Winters smoothing \citep{GelperFriedCroux2010}; for an overview see \citet{Maronna2019}. In deep learning, robust loss functions have so far been studied mainly for regression problems in computer vision \citep{Belagiannis2015, Barron2019}. LSTM models are also used for outlier detection in time series, where observations with large prediction errors are flagged as outliers (see, e.g., \citealp{bontemps2016, TranNguyenThomassey2019, SaidElsayedEtAl2020, Yavuzdogan2025}, and \citealp{BlazquezGarcia2021} for a review). In these approaches the network is, however, usually trained with the squared loss on the contaminated series itself. The robustness of deep learning forecasters as such has received far less attention, and it is tempting to assume that the flexibility and the large number of parameters of a neural network make it resilient to a small fraction of contaminated observations.

In this paper we show that this assumption is not justified and that standard LSTM models are not robust to outliers. We identify three reasons for this: (i) LSTM training minimizes the mean squared error, an unbounded loss under which a single grossly outlying observation can dominate the gradient and hence the fitted parameters; (ii) specific to the sequential setting, an outlier does not only distort the loss at its own time point but also enters the input windows of the subsequent predictions, so that its effect propagates through the recurrence, which is especially harmful when the outlier is close to the forecast origin; and (iii) the standardization by mean and standard deviation which is routinely applied before training is itself non-robust, so that the contamination distorts the model before the training even starts. In our simulations all three channels matter, and under additive contamination the prediction error of a standard LSTM can be several times that of its robust counterpart.

We therefore propose a robust LSTM (robLSTM) which addresses these three problems with three components. First, the series is standardized using the median and the median absolute deviation (MAD). Second, the squared loss is replaced by the Huber loss \citep{Huber1964}, with a tuning constant calibrated to a robust scale estimate of the prediction errors. Third, following the idea of \citet{GelperFriedCroux2010}, observations with an implausibly large scaled prediction error are pulled back towards their predicted values using a three-part redescending Hampel function \citep{redescending_m_estimators}. Since such a cleaning is only reliable when the predictions themselves are robust, cleaning and training are alternated, so that the series and the model are refined together. All three components are cheap, and in our experiments the full procedure required about 40\% more computation time than a standard LSTM.

Although we develop and evaluate the method for LSTM models, none of the three components actually relies on the LSTM architecture. The procedure only requires that (i) the input series can be standardized, (ii) the model is fitted by minimizing a loss function which can be replaced by a robust one, and (iii) the model produces one-step-ahead predictions based on past observations. Hence the approach should be transferable to many other forecasting methods, for example to gated recurrent units \citep[GRU,][]{Cho2014}, temporal convolutional networks \citep[TCN,][]{BaiKolterKoltun2018}, Transformer based models \citep{Vaswani2017} such as the Informer \citep{Zhou2021Informer} or PatchTST \citep{Nie2023PatchTST}, N-BEATS \citep{Oreshkin2020NBEATS} and DeepAR \citep{Salinas2020DeepAR}, and also to methods outside deep learning such as gradient boosting \citep{Friedman2001} with a Huber loss. For models with a likelihood based loss, such as DeepAR, or with direct multi-step outputs, such as N-BEATS, some adaptations are naturally needed. We focus here on LSTM since it is still one of the most widely used neural forecasters, but we illustrate in Section~\ref{sec:gefcom} for GRU and TCN models that the approach carries over without changes. A systematic study of further architectures is left for future work.

A robust forecaster naturally yields an outlier detection rule as a by-product: an observation whose scaled prediction error is large relative to a robust scale estimate is flagged as an outlier. Since the prediction is  based on the cleaned  series, the masking effects which affect non-robust detection rules are largely avoided. We therefore also study robLSTM as an outlier detection method, using the synthetic benchmark of \citet{LaiEtAl2021}, which contains global, contextual, shapelet, seasonal and trend outliers.

The main contributions of this paper are thus the following: (i) using simulations under different nonstationarity profiles and contamination schemes, we demonstrate that standard LSTM forecasters are not robust to outliers, and we identify the three channels through which the outliers act; (ii) we propose robLSTM, a simple and computationally cheap procedure which combines robust standardization, a robust loss function and iterative cleaning, and which is applicable to other neural forecasters as well, as we illustrate for GRU and TCN models; (iii) we show that robLSTM keeps the accuracy of a standard LSTM on clean data, is clearly better under additive outliers and outperforms robust ARIMA once the data are nonstationary, while it gives no advantage under heavy-tailed innovations; (iv) we confirm these findings on real electricity load data;
%and can then even be somewhat worse for stationary data, and we 
and (v) we evaluate robLSTM as an outlier detection method and compare it with classical and machine learning based detectors.

The structure of the paper is as follows. Section~\ref{sec:lstm} reviews the LSTM model and fixes the notation. In Section~\ref{sec:robust_lstm} the robust LSTM is introduced. Section~\ref{sec:simulations} reports an extensive simulation study, which compares robLSTM with LSTM, ARIMA and robust ARIMA and examines the contribution of each robustness component as well as the computational cost. Section~\ref{sec:real_data} illustrates robLSTM on the electricity load data of \citet{Hong2014GEF}, where also robust GRU and TCN models are considered, Section~\ref{sec:outlier_detection} studies robLSTM as an outlier detection method, and Section~\ref{sec:conc} concludes the paper with a discussion.

\section{LSTM and related work}
\label{sec:lstm}

\subsection{The LSTM model}
\label{sec:lstm_model}

Long short-term memory \citep[LSTM,][]{HochreiterSchmidhuber1997} is a recurrent neural network which is mainly used for predicting sequential data based on the earlier values of the sequence. For a univariate time series $y_1, \dots, y_T$, the observation $y_t$ is predicted from the $l$ previous observations $y_{t-l}, \dots, y_{t-1}$, where $l$ is called the look-back window length. Usually the series is first standardized, most often by its mean and standard deviation, and the model is then fitted to the $T - l$ pairs of input windows and target values. The LSTM processes the input window step by step and updates two states at each step, the cell state and the hidden state, which are sometimes described as long-term and short-term memory, respectively. The cell state carries the relevant information through the whole input window, while the hidden state holds the information most immediately relevant for the next value. How much information is kept, added and passed on is controlled by three gates, the forget gate, the input gate and the output gate \citep{HochreiterSchmidhuber1997, forget_gate}.

More formally, let $\bs h_s, \bs c_s \in \mathbb{R}^H$ denote the hidden state and the cell state after the recurrence step $s = 1, \dots, l$, where $H$ is the number of hidden units, and let both states be initialized as $\bs h_0 = \bs c_0 = \bs 0$. Further, let $\bs x_s \in \mathbb{R}^d$ be the input at step $s$. At each step, the input $\bs x_s$ and the previous hidden state $\bs h_{s-1}$ are combined in the forget gate $\bs f_s$, the input gate $\bs i_s$ and the output gate $\bs o_s$, each of which is a single feedforward layer with the sigmoid activation $S$, so that
\begin{align}
    \bs f_s &= S(\bs W_f \bs x_s + \bs U_f \bs h_{s-1} + \bs b_f), \\
    \bs i_s &= S(\bs W_i \bs x_s + \bs U_i \bs h_{s-1} + \bs b_i), \\
    \bs o_s &= S(\bs W_o \bs x_s + \bs U_o \bs h_{s-1} + \bs b_o),
\end{align}
where $\bs W_f, \bs W_i, \bs W_o \in \mathbb{R}^{H \times d}$, $\bs U_f, \bs U_i, \bs U_o \in \mathbb{R}^{H \times H}$ and $\bs b_f, \bs b_i, \bs b_o \in \mathbb{R}^H$ are trainable parameters. Each gate thus produces a vector in $[0,1]^H$ which controls how much information passes through it. The forget gate determines how much of the previous cell state is retained, and the input gate how much is added from the candidate update
\begin{align}
    \tilde{\bs c}_s = \tanh(\bs W_c\bs x_s + \bs U_c \bs h_{s-1} + \bs b_c),
\end{align}
with further trainable parameters $\bs W_c$, $\bs U_c$ and $\bs b_c$. The output gate finally determines how much of the updated cell state enters the new hidden state. The two states are hence updated as
\begin{align}
    \bs c_s &= \bs f_s \odot \bs c_{s-1} + \bs i_s \odot \tilde{\bs c}_s, \\
    \bs h_s &= \bs o_s \odot \tanh(\bs c_s),
\end{align}
where $\odot$ denotes element-wise multiplication. The cell state $\bs c_s$ thus accumulates information additively over the steps, which is what allows the LSTM to retain relevant information over long sequences, while $\bs h_s$ is a gated and bounded version of it.

An LSTM model usually consists of $L \geq 1$ consecutive LSTM layers with $H^{(1)}, \dots, H^{(L)}$ hidden units. In the univariate case the inputs of the first layer are the previous observations, $x_s = y_{t-l+s-1}$, $s = 1, \dots, l$, so that $d = 1$, and the inputs of each further layer are the hidden states of the previous layer, which allows the model to capture more complex dynamics. The final hidden state $\bs h^{(L)}_l$ of the last layer is passed to a dense layer, or a small feedforward network $g$, which gives the prediction $\hat y_t = g(\bs h^{(L)}_l)$. All parameters, collected in $\bs \theta$, are learned jointly by backpropagation through time, using a gradient based optimizer to minimize
\begin{align}
    \frac{1}{T - l} \sum_{t = l+1}^{T} \mathcal{L}\big(y_t, \hat y_t(\bs \theta)\big),
    \label{eq:lstm_objective}
\end{align}
where the standard choice is the squared loss $\mathcal{L}(y, \hat y) = (y - \hat y)^2$. For detailed discussions of the LSTM and its extensions see, e.g., \citet{Houdt2020ARO} and \citet{Yuetal:2019}.

Note that each observation $y_s$ appears in (\ref{eq:lstm_objective}) not only as the target of $\hat y_s$, but also in the input windows of the $l$ subsequent predictions $\hat y_{s+1}, \dots, \hat y_{s+l}$. A single outlier can therefore affect up to $l + 1$ terms of the objective, and, when it occurs among the last $l$ observations, also the input window from which the forecasts are computed. This is the second of the three channels mentioned in Section~\ref{sec:intro}, and it is the reason why a robust loss function alone is not sufficient for the LSTM.

\subsection{LSTM in forecasting and outlier detection}
\label{sec:related_work}

LSTM models and other recurrent networks are by now a standard tool in time series forecasting (for a recent review see \citealp{Hewamalage2021}), and many empirical studies compare them with ARIMA models, often in favor of the LSTM (see, e.g., \citealp{SiamiNaminiTavakoliSiamiNamini2018, Ma2020}). In these comparisons the data are, however, usually taken as given, and the effect of outliers on the fitted networks is rarely addressed.

LSTM models are also widely used for outlier detection in time series, and two approaches can be distinguished (see \citealp{BlazquezGarcia2021} for a general review). In prediction based approaches the LSTM is fitted as a forecaster, and observations whose prediction errors are large compared to the typical errors are flagged as outliers \citep{Malhotra2015, bontemps2016, Hundman2018, TranNguyenThomassey2019}. In reconstruction based approaches an LSTM autoencoder is trained to reconstruct windows of the series, and windows with a large reconstruction error are flagged \citep{Malhotra2016, SaidElsayedEtAl2020, Yavuzdogan2025}. Both approaches usually rely on the squared loss and assume that the training data are free of outliers, or at least that they contain so few outliers that their effect on the fit can be neglected. If this is not the case, the network partly adapts to the outliers, which then have smaller prediction or reconstruction errors and may be missed. This is the well-known masking effect, and the robust approach proposed in Section~\ref{sec:robust_lstm} is designed to avoid it. For a systematic comparison of detection methods, \citet{LaiEtAl2021} proposed a taxonomy of point outliers (global and contextual) and pattern outliers (shapelet, seasonal and trend), together with synthetic and real benchmark data sets, which we use in Section~\ref{sec:outlier_detection}.

Robust loss functions such as the Huber loss have been used also for neural networks, mainly in deep regression \citep{Belagiannis2015, Barron2019}. A common alternative in practice is to clean the series before the model is fitted, for example with the Hampel identifier \citep{Pearson2002}, which compares each observation with the median of a moving window. Such filters are, however, local and model free, and they do not take the temporal dynamics learned by the forecasting model into account. In robLSTM the cleaning is instead based on the predictions of the robustly fitted model itself, in the spirit of the robust exponential and Holt-Winters smoothing of \citet{GelperFriedCroux2010}. To our knowledge, such a combination of robust standardization, a robust loss function and model based iterative cleaning has not been considered before for recurrent neural networks.

\section{Robust LSTM}
\label{sec:robust_lstm}

The robust LSTM (robLSTM) proposed in this paper modifies the standard LSTM at three places, each of which addresses one of the three channels through which outliers affect the fit (see Section~\ref{sec:intro}): (i) the series is standardized in a robust way, (ii) the squared loss in (\ref{eq:lstm_objective}) is replaced by the Huber loss, and (iii) the series is cleaned iteratively based on the predictions of the model itself. The three components are described in Sections~\ref{sec:robust_standardization}--\ref{sec:cleaning}, and Section~\ref{sec:iterations} explains how they are combined into one procedure, which is also illustrated in Figure~\ref{fig:robLSTM}. Note that none of the steps uses the specific structure of the LSTM, so that the same procedure can be applied to other forecasting models which are fitted by minimizing a loss function.

\subsection{Robust standardization}
\label{sec:robust_standardization}

Throughout we use the median absolute deviation (MAD) as robust measure of scale. For a sequence of numeric values $x_1, \dots, x_n$ it is defined as
\begin{align}
    \text{MAD}(x_1, \dots, x_n) = 1.4826 \, \text{Med}(|x_1|, \dots, |x_n|),
    \label{eq:mad}
\end{align}
where the constant $1.4826$ makes the MAD a consistent estimator of the standard deviation at the normal distribution. Note that the MAD in (\ref{eq:mad}) is computed around zero, which is natural for prediction errors, while for the observations themselves the median has to be subtracted first. Before the training, the series is therefore standardized as
\begin{align}
    y_t \leftarrow \frac{y_t - m}{\text{MAD}(y_1 - m, \dots, y_T - m)}, \quad m = \text{Med}(y_1, \dots, y_T),
    \label{eq:robust_standardization}
\end{align}
which we refer to as median/MAD standardization. It replaces the usual standardization by mean and standard deviation, which can be distorted heavily by a few large outliers already before the training starts. The standardization is done only once at the beginning of the procedure, and for simplicity we denote the standardized series again by $y_1, \dots, y_T$. The forecasts are naturally transformed back to the original scale at the end.

\subsection{Huber loss}
\label{sec:huber_loss}

The squared loss $L(y, \hat y) = (y - \hat y)^2/2$ grows quadratically in the prediction error, so that a single large error can dominate the objective (\ref{eq:lstm_objective}) and its gradient. To bound the influence of large prediction errors we use instead the Huber loss \citep{Huber1964}
\begin{align}
    L_H(y, \hat{y}) = \begin{cases}
        \frac{1}{2}(y - \hat{y})^2, & |y - \hat{y}| \leq \delta, \\
        \delta \left(|y - \hat{y}| - \frac{1}{2}\delta\right), & |y - \hat{y}| > \delta,
    \end{cases}
    \label{eq:huber}
\end{align}
where $\delta > 0$ is a tuning constant. The Huber loss is quadratic for small prediction errors and linear for errors larger than $\delta$, and hence the gradient of a single term is bounded by $\delta$. The smaller $\delta$, the more robust is the loss, while for $\delta \to \infty$ the squared loss is obtained again. Since the Huber loss is differentiable everywhere, it can be used in the gradient based training of the LSTM without any further modifications.

We set $\delta = 2 s_e$, where $s_e$ is a robust measure of scale of the prediction errors. The value $2$ is motivated by the normal distribution, under which about 95\% of the prediction errors are smaller than $2 s_e$ in absolute value, so that the large majority of the observations is treated as under the squared loss. In the first fit no prediction errors are yet available, and we use $s_e = 1$, which is the scale of the series after the median/MAD standardization (\ref{eq:robust_standardization}). Since the prediction errors are usually smaller than the observations themselves, the first fit is thus somewhat less robust than the later ones. In each of the following iterations, $s_e$ is then taken as the scale $\hat\sigma$ of the current prediction errors, see Section~\ref{sec:cleaning}.

\subsection{Cleaning of the series}
\label{sec:cleaning}

The Huber loss limits the influence of an outlier on its own term of the objective, but, as discussed in Section~\ref{sec:lstm_model}, the outlier enters also the input windows of the $l$ subsequent predictions. To remove also this effect, we clean the series in the spirit of the robust exponential and Holt-Winters smoothing of \citet{GelperFriedCroux2010}. The idea is that an observation which is far from its one-step-ahead prediction deviates from what is expected given the past, and is therefore potentially outlying. Such an observation is then replaced by a value closer to its prediction.

\begin{figure}
    \centering
    \includegraphics[width=0.5\linewidth]{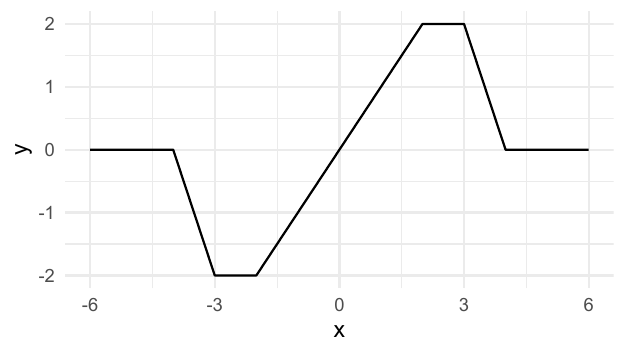}
    \caption{The three part redescending Hampel function with the parameters $(k_1, k_2, k_3) = (2, 3, 4)$.}
    \label{fig:hampel}
\end{figure}

More precisely, let $\hat y_t$, $t = l+1, \dots, T$, be the one-step-ahead predictions of the current model, let $e_t = y_t - \hat y_t$ be the corresponding prediction errors, and let
\begin{align}
    \hat\sigma = \text{MAD}(e_{l+1}, \dots, e_T)
    \label{eq:sigma_hat}
\end{align}
be their robust scale. The cleaned series is then given by
\begin{align}
    y^*_t = \psi\left(\frac{e_t}{\hat\sigma}\right)\hat\sigma + \hat y_t, \qquad t = l+1, \dots, T,
    \label{eq:cleaning}
\end{align}
and $y^*_t = y_t$ for $t = 1, \dots, l$, where $\psi$ is a bounded function with $\psi(x) = x$ for small $|x|$. For prediction errors which are not too large, the cleaning hence returns the observed value, $y^*_t = y_t$, while for large prediction errors the observation is pulled towards its prediction. As $\psi$ we use the three-part redescending Hampel function \citep{redescending_m_estimators}
\begin{align}
    \psi_{k_1,k_2,k_3}(x) = \begin{cases}
        x, & |x| \leq k_1, \\
        k_1 \,\text{sign}(x), & k_1 < |x| < k_2, \\
        k_1 \dfrac{k_3 - |x|}{k_3 - k_2} \,\text{sign}(x), & k_2 \leq |x| < k_3, \\
        0, & |x| \geq k_3,
    \end{cases}
    \label{eq:hampel}
\end{align}
where $0 < k_1 < k_2 < k_3$ are cutoff values. Observations with a scaled prediction error $|e_t|/\hat\sigma \leq k_1$ are thus not changed, those with a scaled prediction error between $k_1$ and $k_2$ are moved to $\hat y_t + k_1 \hat\sigma \,\text{sign}(e_t)$, and those with a scaled prediction error larger than $k_3$ are replaced by their predictions. Between $k_2$ and $k_3$ the function decreases linearly, so that very large outliers have no influence at all on the cleaned series. Our default choice is $(k_1, k_2, k_3) = (2, 3, 4)$, which is shown in Figure~\ref{fig:hampel}.

Note that the cleaning differs from the one of \citet{GelperFriedCroux2010} in one respect. In robust exponential smoothing the cleaning is done sequentially, that is, $y^*_t$ is computed immediately after the prediction of $y_t$ and is then used for the prediction of $y_{t+1}$. An LSTM is, however, trained in epochs over all input windows at the same time, and a sequential cleaning within the training would be both unnatural and expensive. In robLSTM the series is therefore cleaned only after a whole training round of several epochs, and all observations are cleaned at once. The sequential updating is then taken over by the iterations described in Section~\ref{sec:iterations}, since the predictions of the next round are based on the cleaned series. Note also that the prediction errors $e_t$ are always computed with respect to the observed series and not with respect to the cleaned series of the previous round. An observation which was cleaned in an early round, when the model was not yet accurate, can hence be restored in a later round.

The scale estimate (\ref{eq:sigma_hat}) assumes that the variance of the prediction errors is constant over time. A natural alternative is a local scale estimate based on a sliding window of width $w$, for example $\hat\sigma_t = \text{MAD}(e_{t-w+1}, \dots, e_t)$ for $t \geq l + w$, which is then used in (\ref{eq:cleaning}) instead of $\hat\sigma$. We considered this alternative, but in our simulations it did not improve the results, also not in the settings with nonstationary variance (see Section~\ref{sec:conc}). We therefore use the global scale (\ref{eq:sigma_hat}) in robLSTM. A local scale might, however, be of use for series whose variance changes more strongly over time than in the settings considered here.

\subsection{The iterative procedure and forecasting}
\label{sec:iterations}

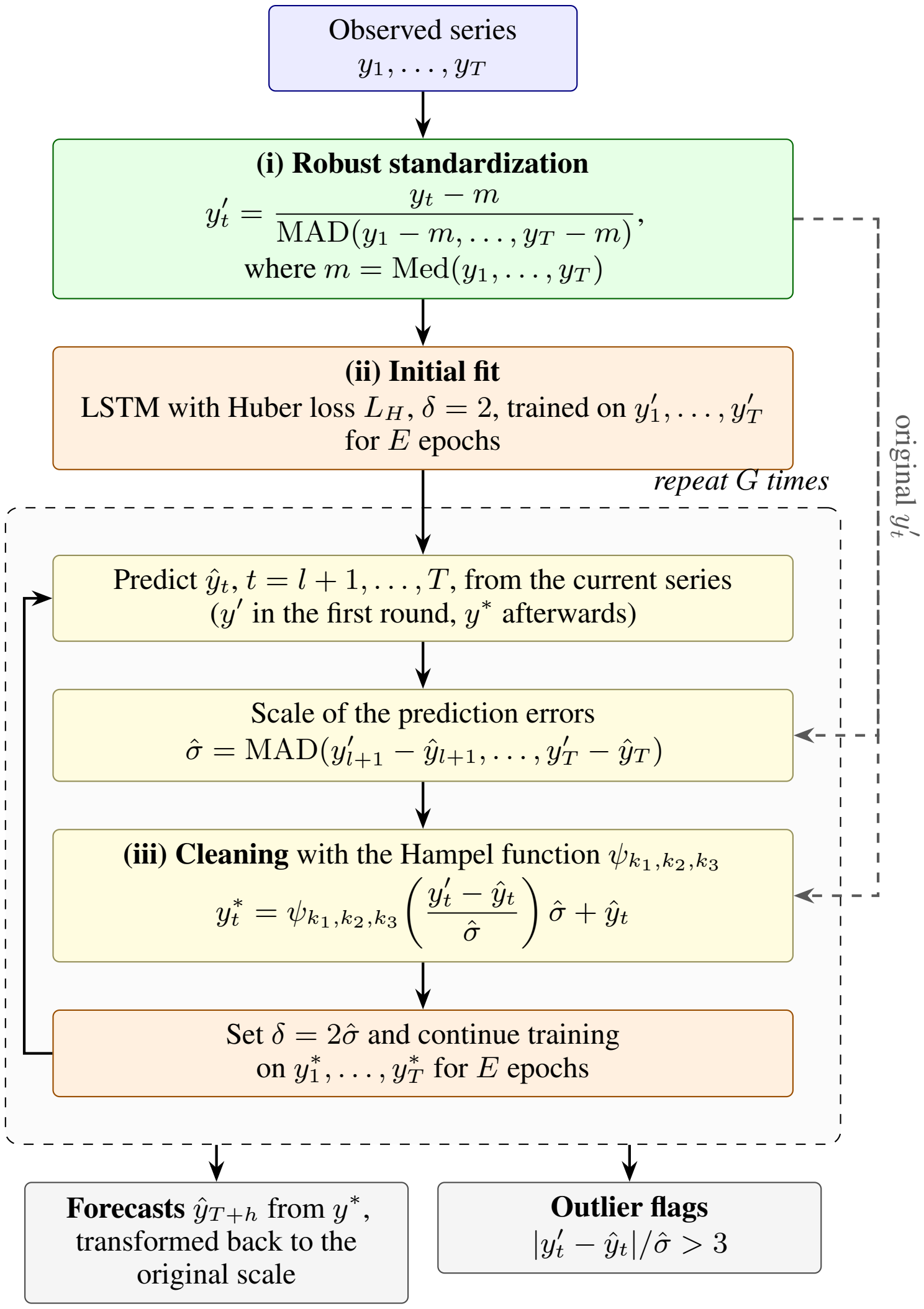
\begin{figure}
    \centering
    % Flow chart of robust LSTM (Figure 2). Included in main.tex via \input{robLSTM_flow}.
% Requires \usepackage{tikz} and \usetikzlibrary{positioning,fit,arrows.meta,backgrounds,calc}.
\begin{tikzpicture}[
    node distance = 5mm,
    >={Stealth[length=2.2mm]},
    box/.style = {draw, rounded corners=2pt, align=flush center, text width=7.6cm,
                  inner sep=4pt, minimum height=8mm, font=\small},
    databox/.style = {box, fill=blue!8, draw=blue!50!black, text width=3cm},
    prepbox/.style = {box, fill=green!10, draw=green!40!black},
    fitbox/.style = {box, fill=orange!12, draw=orange!60!black},
    cleanbox/.style = {box, fill=yellow!15, draw=yellow!50!black},
    outbox/.style  = {box, fill=gray!8, draw=gray!60!black, text width=3.8cm},
    mainarrow/.style = {->, thick},
    sidearrow/.style = {->, dashed, thick, gray!70!black},
  ]

  % Input and preprocessing
  \node[databox] (data) {Observed series\\ $y_1, \dots, y_T$};
  \node[prepbox, below=of data] (std)
    {\textbf{(i) Robust standardization}\\[1pt]
     $y'_t = \dfrac{y_t - m}{\mathrm{MAD}(y_1 - m, \dots, y_T - m)}$,\\[1pt]
     where $m = \mathrm{Med}(y_1, \dots, y_T)$};
  \node[fitbox, below=of std] (init)
    {\textbf{(ii) Initial fit}\\[1pt]
     LSTM with Huber loss $L_H$, $\delta = 2$, trained on $y'_1, \dots, y'_T$ for $E$ epochs};

  % Iterative cleaning loop
  \node[cleanbox, below=9mm of init] (pred)
    {Predict $\hat y_t$, $t = l+1, \dots, T$, from the current series\\
     ($y'$ in the first round, $y^*$ afterwards)};
  \node[cleanbox, below=of pred] (scale)
    {Scale of the prediction errors\\[1pt]
     $\hat\sigma = \mathrm{MAD}(y'_{l+1} - \hat y_{l+1}, \dots, y'_T - \hat y_T)$};
  \node[cleanbox, below=of scale] (cln)
    {\textbf{(iii) Cleaning} with the Hampel function $\psi_{k_1,k_2,k_3}$\\[1pt]
     $y^*_t = \psi_{k_1,k_2,k_3}\!\left(\dfrac{y'_t - \hat y_t}{\hat\sigma}\right)\hat\sigma + \hat y_t$};
  \node[fitbox, below=of cln] (refit)
    {Set $\delta = 2\hat\sigma$ and continue training\\ on $y^*_1, \dots, y^*_T$ for $E$ epochs};

  \begin{scope}[on background layer]
    \node[draw, dashed, rounded corners=4pt, fill=gray!3, inner sep=5mm,
          fit=(pred) (scale) (cln) (refit)] (loop) {};
  \end{scope}
  \node[anchor=south east, font=\small\itshape] at (loop.north east) {repeat $G$ times};

  % Outputs
  \node[outbox, below=9mm of refit, xshift=-2.2cm] (fc)
    {\textbf{Forecasts} $\hat y_{T+h}$ from $y^*$,\\ transformed back to the original scale};
  \node[outbox, below=9mm of refit, xshift=2.2cm] (flag)
    {\textbf{Outlier flags}\\[1pt] $|y'_t - \hat y_t| / \hat\sigma > 3$};

  % Main flow
  \draw[mainarrow] (data) -- (std);
  \draw[mainarrow] (std) -- (init);
  \draw[mainarrow] (init) -- (pred);
  \draw[mainarrow] (pred) -- (scale);
  \draw[mainarrow] (scale) -- (cln);
  \draw[mainarrow] (cln) -- (refit);
  \draw[mainarrow] (refit.west) -- ++(-3mm, 0) |- (pred.west);
  \draw[mainarrow] (loop.south) ++(-2.2cm, 0) -- (fc.north);
  \draw[mainarrow] (loop.south) ++(2.2cm, 0) -- (flag.north);

  % The prediction errors are always computed against the standardized original series
  \draw[sidearrow] (std.east) -- ++(9mm, 0) |- (scale.east);
  \draw[sidearrow] ($(std.east) + (9mm, 0)$) |- (cln.east);
  \node[font=\footnotesize, text=gray!70!black, rotate=-90, anchor=south]
    at ($(std.east)!0.5!(scale.east) + (9mm, 0)$) {original $y'_t$};
\end{tikzpicture}
    \caption{Flow chart of robust LSTM. After a robust standardization (i), an LSTM with Huber loss (ii) is fitted. In each of the $G$ iterations the series is then cleaned (iii) based on the current predictions, the tuning constant $\delta$ of the Huber loss is updated, and the training is continued on the cleaned series. The prediction errors are always computed with respect to the standardized observed series $y_t$ (dashed arrows). In the simulations, $G = 7$, $E = 20$ and $(k_1, k_2, k_3) = (2, 3, 4)$.}
    \label{fig:robLSTM}
\end{figure}

Cleaning is only reliable when the predictions themselves are robust, that is, when they are not distorted by earlier outliers. While this is not true for the observed series, it becomes increasingly true for the cleaned series. We therefore alternate the training and the cleaning as follows (see also Figure~\ref{fig:robLSTM}). After the median/MAD standardization (\ref{eq:robust_standardization}), the LSTM is first trained for $E$ epochs with the Huber loss (\ref{eq:huber}) and $\delta = 2$. Then the following steps are repeated $G$ times: (a) the one-step-ahead predictions $\hat y_t$ are computed from the current series, which is the observed series in the first round and the cleaned series afterwards; (b) the scale $\hat\sigma$ of the prediction errors is computed as in (\ref{eq:sigma_hat}) and the cleaned series $y^*_1, \dots, y^*_T$ as in (\ref{eq:cleaning}); and (c) the tuning constant of the Huber loss is set to $\delta = 2\hat\sigma$, and the training of the current model is continued for $E$ further epochs on the cleaned series. In total the model is thus trained for $(G + 1)E$ epochs. In the simulations of Section~\ref{sec:simulations} we use $G = 7$ and $E = 20$, which gives 160 epochs in total, and we study the effect of the number of iterations in Section~\ref{sec:hyperparameter_sensitivity}.

The forecasts $\hat y_{T+h}$, $h = 1, \dots, H$, are computed recursively from the last $l$ values of the final cleaned series $y^*_1, \dots, y^*_T$, and not from the observed series, where for $h > 1$ the earlier forecasts are used as inputs. Hence also an outlier close to the forecast origin is cleaned before it enters the input window of the forecasts, which is the situation considered in Setting AOend in Section~\ref{sec:simulations}. The forecasts are finally transformed back to the original scale using $m$ and the MAD in (\ref{eq:robust_standardization}).

Compared to a standard LSTM, the procedure requires in each iteration only one additional prediction over the training data and the computation of (\ref{eq:sigma_hat}) and (\ref{eq:cleaning}), while the total number of epochs can be kept the same. The additional computational cost is therefore small, and in our experiments the full procedure required about 40\% more computation time than a standard LSTM (see Table~\ref{tab:computation_times}).

\section{Simulations}
\label{sec:simulations}

In this section the forecasting performance of robLSTM is studied by simulations. The simulations are designed to answer the following questions: (i) How strongly are the forecasts of a standard LSTM affected by different types of outliers? (ii) Which of the three robustness components of Section~\ref{sec:robust_lstm} are needed, and what is their computational cost? (iii) How does robLSTM compare with the standard LSTM and with classical and robust ARIMA models when the data are clean, contaminated by additive outliers or heavy-tailed, and how does this depend on the nonstationarity of the data? The structure of the section is as follows. Section~\ref{sec:sim_settings} describes the data generating processes, the contamination schemes and the models. Section~\ref{sec:hyperparameter_sensitivity} addresses question (ii), Section~\ref{sec:main_simulations} questions (i) and (iii), and Section~\ref{sec:sim_summary} summarizes the results. A real data example is given in Section~\ref{sec:real_data}, and the use of robLSTM for outlier detection is considered in Section~\ref{sec:outlier_detection}.

\subsection{Simulation design}
\label{sec:sim_settings}

In all settings the data are generated from the time-varying autoregressive process of order $R$
\begin{align}
    y_t &= \mu(t) + \sigma(t)\epsilon_t, &&t = 1,\dots, R, \nonumber \\
    y_t &= \mu(t) + \sum_{r=1}^R \gamma_r(t) \big(y_{t-r} - \mu(t-r)\big) + \sigma(t)\epsilon_t, &&t = R +1, \dots, T + H,
\label{eq:ar}
\end{align}
where $\mu(t)$ is a trend function, $\gamma_r(t)$, $r = 1, \dots, R$, are the functions of the autoregressive coefficients, $\sigma(t)$ is a scale function, and $\epsilon_1, \dots, \epsilon_{T+H}$ are independent and identically distributed innovations. For constant functions $\mu(t) = 0$, $\gamma_r(t) = \gamma_r$ and $\sigma(t) = \sigma$, model (\ref{eq:ar}) reduces to the usual stationary AR($R$) process, while time-varying functions allow to control the type and the amount of nonstationarity. For the autoregressive coefficients we use
\begin{align}
    \gamma_r(t) = \alpha_{\gamma_r}\cos\left(\frac{2 \pi t b_{\gamma_r}}{T} - c_{\gamma_r} \right), \quad r = 1, \dots, R,
    \label{eq:nonstationary_ar}
\end{align}
where $0 \leq \alpha_{\gamma_r} < 1$ is an amplitude, $b_{\gamma_r}$ a frequency and $c_{\gamma_r}$ a shift parameter. Similarly, a time-varying scale is obtained as
\begin{align}
    \sigma(t) = \alpha_\sigma\left(\cos\left(\frac{2 \pi t b_\sigma}{T} - c_\sigma\right) + 1.1\right),
    \label{eq:nonstationary_var}
\end{align}
where the constant $1.1$ ensures that $\sigma(t) \in [0.1\,\alpha_\sigma, 2.1\,\alpha_\sigma]$ is always positive, and the trend as
\begin{align}
    \mu(t) = \theta_{\mu} \frac{t}{T} + \alpha_\mu \cos\left(\frac{2 \pi t b_\mu}{T} - c_\mu\right),
    \label{eq:nonstationary_trend}
\end{align}
where $\theta_{\mu}$ controls the linear part and $\alpha_\mu$, $b_\mu$ and $c_\mu$ the cyclical part of the trend.

\begin{figure}[h]
\centering
\begin{subfigure}{0.475\textwidth}
\centering
\includegraphics[width=\textwidth]{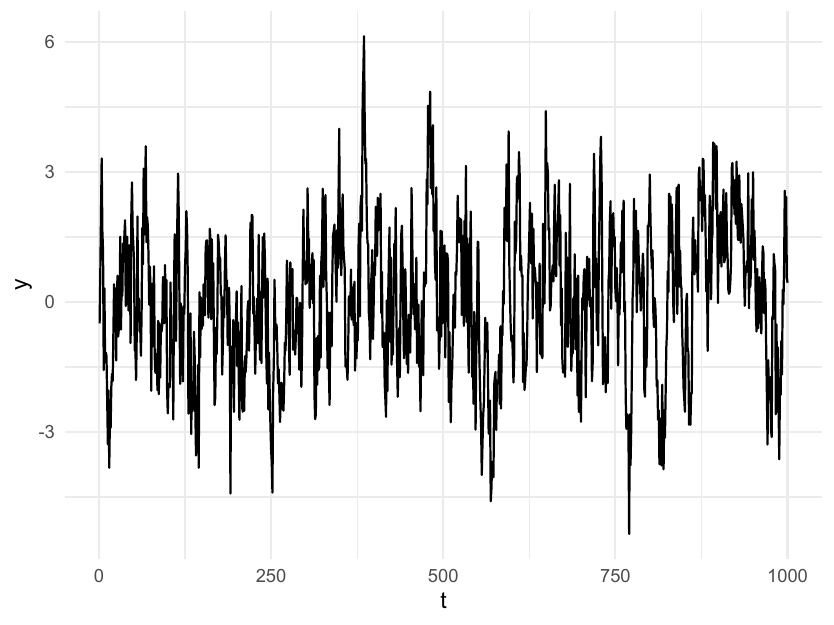}
\caption{Stationary}
\end{subfigure}
\begin{subfigure}{0.475\textwidth}
\centering
\includegraphics[width=\textwidth]{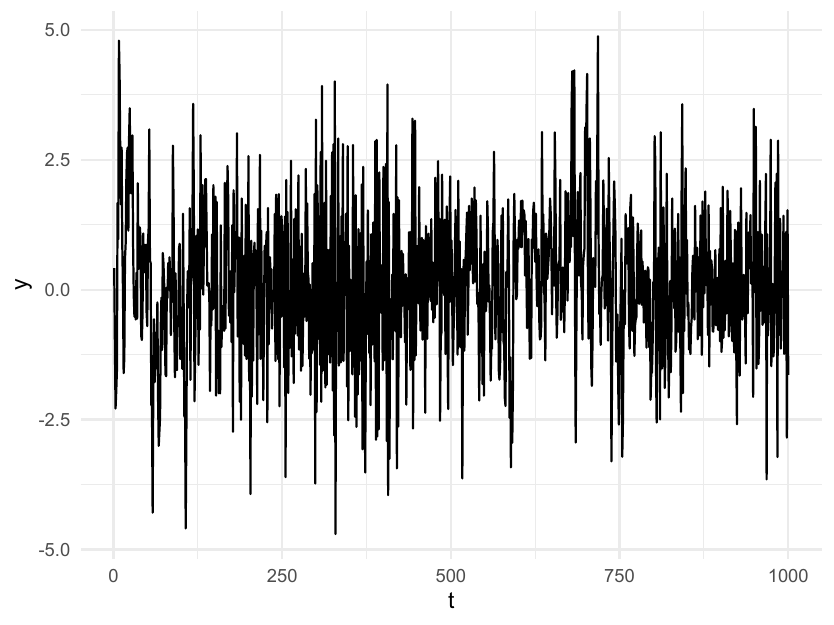}
\caption{Nonstationary AR}
\end{subfigure}
\begin{subfigure}{0.475\textwidth}
\centering
\includegraphics[width=\textwidth]{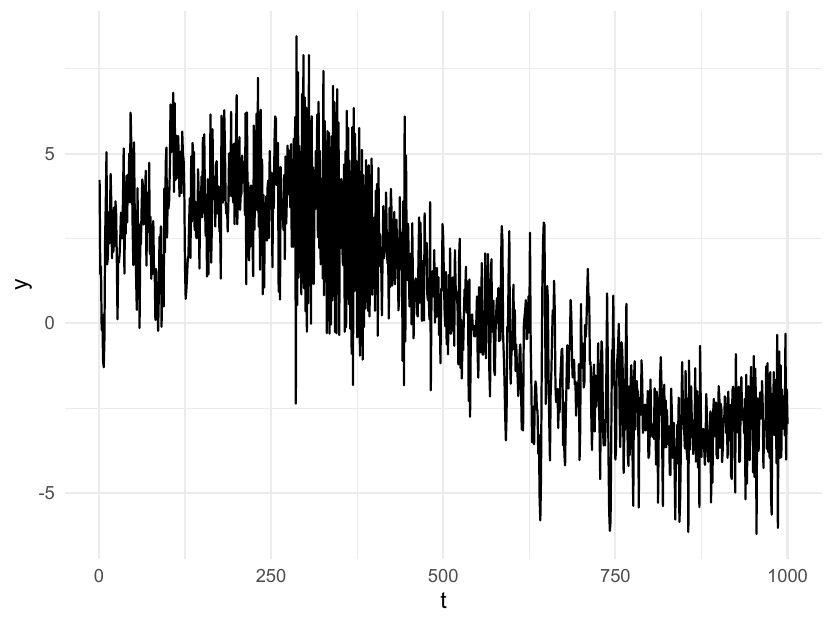}
\caption{Nonstationary AR and trend}
\end{subfigure}
\begin{subfigure}{0.475\textwidth}
\centering
\includegraphics[width=\textwidth]{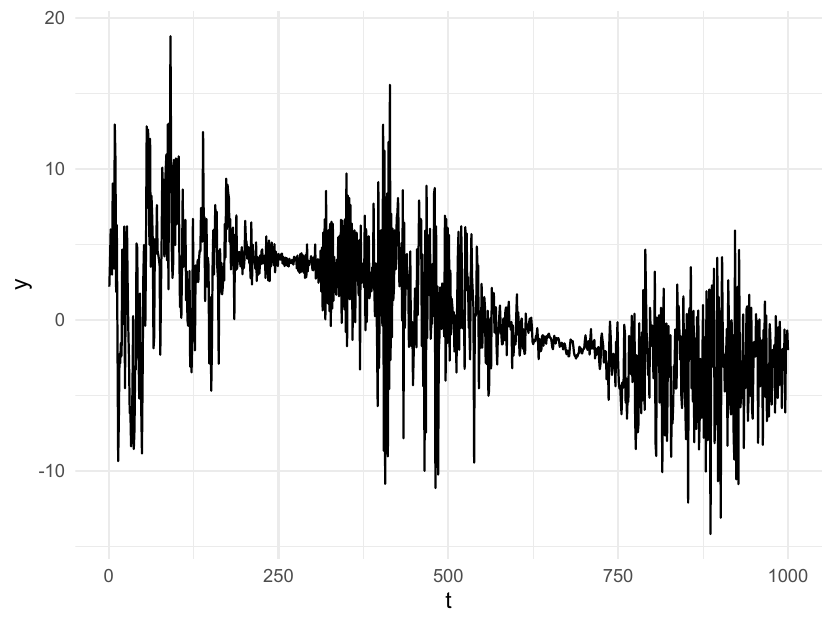}
\caption{Nonstationary AR, variance and trend}
\end{subfigure}

\caption{The stationary setting and the three nonstationarity settings without outliers.}
\label{fig:nonstationary_settings}
\end{figure}

In all simulations $R = 2$, and $T + H = 1010$ observations are generated, of which the first $T = 1000$ are used for training and the last $H = 10$ for the evaluation of the forecasts. We consider the following four nonstationarity settings, which are shown in Figure~\ref{fig:nonstationary_settings}:

\textbf{Setting 1 (stationary data):} constant functions $\mu(t) = 0$, $\gamma_1(t) = 0.5$, $\gamma_2(t) = 0.3$ and $\sigma(t) = 1.2$.

\textbf{Setting 2 (nonstationary AR):} as Setting 1, but with time-varying coefficients (\ref{eq:nonstationary_ar}) with $(\alpha_{\gamma_1}, b_{\gamma_1}, c_{\gamma_1}) = (0.6, 1.5, 0)$ and $(\alpha_{\gamma_2}, b_{\gamma_2}, c_{\gamma_2}) = (0.3, 0.7, 1)$.

\textbf{Setting 3 (nonstationary AR and trend):} as Setting 2, but with the trend (\ref{eq:nonstationary_trend}) with $(\theta_\mu, \alpha_\mu, b_\mu, c_\mu) = (1, 1, 0.8, 0.5)$.

\textbf{Setting 4 (nonstationary AR, trend and variance):} as Setting 3, but with the time-varying scale (\ref{eq:nonstationary_var}) with $(\alpha_\sigma, b_\sigma, c_\sigma) = (2, 2.5, 1)$, so that $\sigma(t)$ varies between $0.2$ and $4.2$.

Setting 1 serves as a baseline under which the ARIMA models described below are correctly specified. Settings 2 to 4 then depart increasingly from stationarity, first in the autoregressive coefficients, then also in the level and finally also in the variance. Since an LSTM makes no assumption of stationarity, it is expected to be less affected by this than the ARIMA models.

Each nonstationarity setting is combined with the following five contamination schemes. Outliers are only placed at time points $t = l+1, \dots, T$, so that the first input window and the test period remain clean.

\textbf{Setting C (clean data):} standard normal innovations and no outliers.

\textbf{Setting AO (additive outliers):} standard normal innovations, and 5\% of the observations, chosen at random, are replaced by the value 100.

\textbf{Setting AOend (additive outliers at the end):} as Setting AO, but one of the outliers is placed at the last training time point $t = T$.

\textbf{Setting AOmod (moderate additive outliers at the end):} as Setting AOend, but the outliers are of moderate size, $y_t \leftarrow y_t + \epsilon^*_t$ with $\epsilon^*_t \sim N(7, 1)$.

\textbf{Setting T (heavy-tailed innovations):} no outliers, but the innovations follow a $t$-distribution with two degrees of freedom.

This gives in total $4 \times 5 = 20$ settings, which we denote by the contamination scheme followed by the number of the nonstationarity setting, for example AOend 3. Setting C shows the price which has to be paid for the robustness when no outliers are present. Settings AO and AOend contain gross outliers, where in AOend the outlier directly precedes the forecast origin, which is the case in which an outlier has the largest effect on the forecasts. Setting AOmod contains outliers which are more difficult to distinguish from the regular observations, and Setting T finally contains no outliers in the strict sense. Under heavy-tailed innovations an extreme value is a genuine part of the process and affects also the following observations, which is not the situation for which the cleaning of Section~\ref{sec:cleaning} is designed. Note that in all three outlier settings the outliers are positive, so that they also shift the level of the series. Outliers of varying sign and size, as well as patches of outliers, are not considered here.

Each setting is replicated 1000 times. As performance measure we use for each forecast horizon $h = 1, \dots, H$ the mean absolute error
\begin{align}
\label{eq:mae}
    \text{MAE}_h = \frac{1}{1000}\sum_{i = 1}^{1000} \big|y^{(i)}_{T + h} - \hat{y}_{T + h}^{(i)}\big|,
\end{align}
where $y^{(i)}_{T + h}$ is the true value in replication $i$ and $\hat{y}_{T + h}^{(i)}$ its forecast. In all tables the standard errors of the MAEs are given in brackets, and to save space only the horizons $h = 1$, $2$ and $10$ are reported.

All LSTM models use a look-back window of length $l = 10$ and two LSTM layers with 64 hidden units each. Both layers have L1 and L2 regularization with rate 0.005 and are followed by dropout layers with dropout rate 0.5, since without regularization the models overfitted clearly in preliminary simulations. The models are trained with batch size 64 using the Adam optimizer \citep{kingma2015adam}, where the learning rate is reduced from 0.001 to 0.0001 over the first 5000 steps by a polynomial decay of power 2. After each cleaning step the optimizer is restarted with the constant learning rate 0.0001. The multi-step forecasts are obtained recursively as described in Section~\ref{sec:iterations}.

As benchmarks we use ARIMA \citep{box2015time} and robust ARIMA \citep[robARIMA,][]{chang1988estimation} models, fitted with the function \texttt{arima} of base R and the function \texttt{arima.rob} of the R package \texttt{robustarima} \citep{robustarima}, respectively, with default settings otherwise. Both models are fitted with the true autoregressive order $R = 2$ and without moving average or differencing terms, which gives them an advantage in Setting 1. Note, however, that neither model contains a trend term, so that both are misspecified in Settings 3 and 4. This is intended, as we want to illustrate the effect of a nonstationarity which is not modeled explicitly, but naturally the ARIMA models could be improved there by a suitable specification of the trend.

All computations were done in R 4.5.2 \citep{Rcoreteam} using the R packages \texttt{tensorflow} \citep{tensorflow}, \texttt{keras3} \citep{keras3} and \texttt{robustarima} \citep{robustarima}, and the simulations were run on the CSC Roihu high-performance computing cluster.

\subsection{Contribution of the robustness components}
\label{sec:hyperparameter_sensitivity}

To see which of the three components of robLSTM are needed, we compare the six model configurations given in Table~\ref{tab:hyperparam_config} in Settings AOend 1 to AOend 4, which we consider the most difficult ones. The configurations differ in the standardization (mean/standard deviation or median/MAD), the loss function (squared or Huber loss), the number of cleaning steps (0, 1 or 7) and the $\psi$ function used for the cleaning. Besides the redescending Hampel function with $(k_1, k_2, k_3) = (2, 3, 4)$ we consider also the monotone Huber type function obtained for $k_1 = 2$ and $k_2 = k_3 = \infty$ (robLSTM.H). To make the configurations comparable, all models are trained for 160 epochs in total, that is, with one cleaning step the series is cleaned after 80 epochs, and with seven cleaning steps after every 20 epochs.

\begin{table}[ht]
\centering
\caption{Model configurations compared in Section~\ref{sec:hyperparameter_sensitivity}.}
\label{tab:hyperparam_config}
\bigskip
\begin{tabular}{rrrrr}
  \hline
 & Standardization & Loss & Cleaning steps & $(k_1, k_2, k_3)$  \\ 
  \hline
 LSTM & Mean/Sd & MSE & 0 & NA \\ 
 LSTM.H & Mean/Sd & Huber & 0 & NA \\
 robLSTM.0 & Median/MAD & Huber & 0 & NA \\
 robLSTM.1 & Median/MAD & Huber & 1 & $(2, 3, 4)$ \\
 robLSTM & Median/MAD & Huber & 7 & $(2, 3, 4)$ \\
 robLSTM.H & Median/MAD & Huber & 7 & $(2, \infty, \infty)$ \\ 
   \hline
\end{tabular}
\end{table}

The results in Table~\ref{tab:hyperparameter_sim} show first that the Huber loss alone is not sufficient. Compared to the standard LSTM, LSTM.H reduces the errors by about one third to one half, but they remain two to four times larger than those of the configurations which use also the median/MAD standardization. In Setting AOend 3, for example, the one-step-ahead MAE is 7.89 for LSTM, 5.34 for LSTM.H and 1.27 for robLSTM.0. The robust standardization is hence, together with the robust loss, the most important component. The cleaning improves the forecasts further in all settings except AOend 2, where all robust configurations perform equally. The improvement is largest in the settings with a trend and for longer horizons. In Setting AOend 4, the MAE for $h = 10$ decreases from 1.87 without cleaning to 1.15 with seven cleaning steps. The redescending Hampel function is in most cases better than the monotone one in Settings AOend 1, 3 and 4, in AOend 4 for $h = 10$ for example 1.15 compared to 1.68, which is natural since with a monotone $\psi$ function gross outliers keep some influence on the cleaned series. One and seven cleaning steps, finally, give practically identical results.

\begin{table}[ht]
\centering
\caption{Mean absolute forecast errors over 1000 replications in Settings AOend 1 to AOend 4 for the model configurations of Table~\ref{tab:hyperparam_config}. Standard errors are given in brackets, and $h$ denotes the forecast horizon.}
\bigskip

\subfloat[Setting AOend 1 (additive outliers at the end, stationary data)]{
\resizebox{\textwidth}{!}{
\begin{tabular}{rllllll}
  \hline
 $h$ & LSTM & LSTM.H & robLSTM.0 & robLSTM.1 & robLSTM & robLSTM.H \\ 
  \hline
1 & 4.94 (0.06) & 2.41 (0.06) & 1.22 (0.05) & 1.15 (0.05) & 1.16 (0.05) & 1.28 (0.05) \\ 
  2 & 5.02 (0.06) & 2.49 (0.06) & 1.35 (0.05) & 1.26 (0.05) & 1.25 (0.05) & 1.48 (0.05) \\ 
  10 & 4.91 (0.06) & 2.40 (0.06) & 1.56 (0.06) & 1.45 (0.06) & 1.45 (0.06) & 1.45 (0.06) \\ 
   \hline
\end{tabular}}}

\subfloat[Setting AOend 2 (additive outliers at the end, nonstationary AR)]{
\resizebox{\textwidth}{!}{
\begin{tabular}{rllllll}
  \hline
 $h$ & LSTM & LSTM.H & robLSTM.0 & robLSTM.1 & robLSTM & robLSTM.H \\ 
  \hline
1 & 4.94 (0.05) & 2.31 (0.05) & 1.18 (0.05) & 1.19 (0.05) & 1.19 (0.05) & 1.18 (0.05) \\ 
  2 & 5.12 (0.05) & 2.48 (0.05) & 1.18 (0.05) & 1.16 (0.05) & 1.16 (0.05) & 1.18 (0.05) \\ 
  10 & 4.98 (0.05) & 2.36 (0.05) & 1.19 (0.05) & 1.18 (0.05) & 1.18 (0.05) & 1.18 (0.05) \\  
   \hline
\end{tabular}}}

\subfloat[Setting AOend 3 (additive outliers at the end, nonstationary AR and trend)]{
\resizebox{\textwidth}{!}{
\begin{tabular}{rllllll}
  \hline
 $h$ & LSTM & LSTM.H & robLSTM.0 & robLSTM.1 & robLSTM & robLSTM.H \\ 
  \hline
1 & 7.89 (0.05) & 5.34 (0.05) & 1.27 (0.05) & 1.20 (0.05) & 1.20 (0.05) & 1.21 (0.05) \\ 
  2 & 8.08 (0.05) & 5.51 (0.05) & 1.35 (0.05) & 1.19 (0.05) & 1.20 (0.05) & 1.25 (0.05) \\ 
  10 & 8.13 (0.06) & 5.29 (0.05) & 1.39 (0.05) & 1.19 (0.05) & 1.19 (0.05) & 1.45 (0.05) \\
   \hline
\end{tabular}}}

\subfloat[Setting AOend 4 (additive outliers at the end, nonstationary AR, trend and variance)]{
\resizebox{\textwidth}{!}{
\begin{tabular}{rllllll}
  \hline
 $h$ & LSTM & LSTM.H & robLSTM.0 & robLSTM.1 & robLSTM & robLSTM.H \\ 
  \hline
1 & 7.84 (0.06) & 5.33 (0.05) & 1.57 (0.06) & 1.36 (0.05) & 1.38 (0.05) & 1.44 (0.06) \\ 
  2 & 8.07 (0.06) & 5.53 (0.05) & 1.73 (0.05) & 1.36 (0.05) & 1.36 (0.05) & 1.50 (0.05) \\ 
  10 & 8.18 (0.06) & 5.31 (0.04) & 1.87 (0.05) & 1.18 (0.04) & 1.15 (0.04) & 1.68 (0.05) \\ 
   \hline
\end{tabular}}}
\label{tab:hyperparameter_sim}
\end{table}

Table~\ref{tab:computation_times} gives the median computation times over five runs in Setting C 1, obtained on an Apple M3 Pro with 11 CPU cores and 36 GB of memory. The robust standardization and the Huber loss come practically without additional cost. Each cleaning step adds about 1.2 to 1.4 seconds, which is due to the additional prediction over the training data, the cleaning and the recompilation of the model with the updated $\delta$, since the total number of epochs is the same for all configurations. With seven cleaning steps the computation time thus increases from about 21 to 29 seconds, that is, by about 40\%, and the cost depends on the number of cleaning steps and not on the $\psi$ function.

\begin{table}[ht]
\caption{Median computation times over five runs in Setting C 1 for the model configurations of Table~\ref{tab:hyperparam_config}.}
\bigskip
\centering
\begin{tabular}{rr}
  \hline
 Method & Elapsed time (sec) \\ 
  \hline
LSTM & 21.1 \\ 
LSTM.H & 21.2 \\ 
robLSTM.0 & 21.1 \\ 
robLSTM.1 & 22.5 \\ 
robLSTM & 29.3 \\ 
robLSTM.H & 29.6 \\ 
   \hline
\end{tabular}
\label{tab:computation_times}
\end{table}

Since one and seven cleaning steps perform practically equally and the additional cost of the further cleaning steps is small, we use in the following seven cleaning steps with the redescending Hampel function as default, which we consider the safer choice for series with more outliers or with outliers which are harder to detect. This configuration is denoted simply by robLSTM.

\subsection{Comparison with the benchmark methods}
\label{sec:main_simulations}

We now compare robLSTM with LSTM, ARIMA and robARIMA in all 20 settings. In each replication all four models are fitted to the same training data and the next ten values are forecast. The standard LSTM is trained for 160 epochs, which is the same total number of epochs $(G + 1)E$ as for robLSTM, so that neither model profits from a longer training.

\textbf{Clean data (Table~\ref{tab:res_clean}).} In the stationary Setting C 1 all four methods perform similarly, with a slight advantage for the correctly specified ARIMA models, for example 1.03 compared to 1.07 for robLSTM at $h = 1$. With increasing nonstationarity the ARIMA models fall behind clearly, while LSTM and robLSTM are hardly affected. In Setting C 4, for example, the MAE for $h = 10$ is 2.64 for ARIMA, 1.52 for robARIMA and 1.15 and 1.16 for LSTM and robLSTM. LSTM and robLSTM perform practically equally in all clean settings, so that the robustness of robLSTM comes at almost no cost when there are no outliers.

\begin{table}[ht]
\centering
\caption{Mean absolute forecast errors over 1000 replications in Settings C 1 to C 4 (clean data). Standard errors are given in brackets.}
\bigskip
\subfloat[Setting C 1 (clean, stationary data)]{
\begin{tabular}{rllll}
  \hline
 $h$ & ARIMA & LSTM & robARIMA & robLSTM \\ 
  \hline
1 & 1.03 (0.04) & 1.05 (0.04) & 1.03 (0.04) & 1.07 (0.04) \\ 
  2 & 1.10 (0.04) & 1.12 (0.04) & 1.10 (0.04) & 1.13 (0.04) \\ 
  10 & 1.42 (0.06) & 1.46 (0.06) & 1.42 (0.06) & 1.44 (0.06) \\ 
   \hline
\end{tabular}}

\subfloat[Setting C 2 (clean, nonstationary AR)]{
\begin{tabular}{rllll}
  \hline
 $h$ & ARIMA & LSTM & robARIMA & robLSTM \\ 
  \hline
1 & 1.23 (0.05) & 1.19 (0.05) & 1.23 (0.05) & 1.19 (0.05) \\ 
  2 & 1.23 (0.05) & 1.16 (0.05) & 1.24 (0.05) & 1.16 (0.05) \\ 
  10 & 1.18 (0.05) & 1.18 (0.05) & 1.18 (0.05) & 1.18 (0.05) \\ 
   \hline
\end{tabular}}

\subfloat[Setting C 3 (clean, nonstationary AR and trend)]{
\begin{tabular}{rllll}
  \hline
 $h$ & ARIMA & LSTM & robARIMA & robLSTM \\ 
  \hline
1 & 1.49 (0.06) & 1.20 (0.05) & 1.46 (0.06) & 1.21 (0.05) \\ 
  2 & 1.39 (0.05) & 1.17 (0.05) & 1.39 (0.05) & 1.20 (0.05) \\ 
  10 & 1.53 (0.05) & 1.19 (0.05) & 1.41 (0.05) & 1.21 (0.05) \\ 
   \hline
\end{tabular}}

\subfloat[Setting C 4 (clean, nonstationary AR, trend and variance)]{
\begin{tabular}{rllll}
  \hline
 $h$ & ARIMA & LSTM & robARIMA & robLSTM \\ 
  \hline
1 & 1.73 (0.06) & 1.38 (0.05) & 1.68 (0.07) & 1.38 (0.05) \\ 
  2 & 1.75 (0.06) & 1.32 (0.05) & 1.55 (0.06) & 1.36 (0.05) \\ 
  10 & 2.64 (0.04) & 1.15 (0.05) & 1.52 (0.05) & 1.16 (0.05) \\ 
   \hline
\end{tabular}}
\label{tab:res_clean}
\end{table}

\textbf{Additive outliers (Table~\ref{tab:res_additive}).} Under gross additive outliers the errors of the non-robust methods ARIMA and LSTM increase by a factor of three to seven, to about 5 in Settings AO 1 and AO 2 and to about 8 in Settings AO 3 and AO 4, at all horizons. In the first two settings this corresponds roughly to the shift of the level caused by 5\% outliers of size 100, which suggests that the non-robust methods mainly suffer from a biased level. The robust methods robARIMA and robLSTM, in contrast, stay close to their performance on clean data. In the stationary Setting AO 1 robARIMA is slightly better than robLSTM, but in the nonstationary Settings AO 3 and AO 4 robLSTM is clearly better, in AO 4 for $h = 10$ for example 1.16 compared to 1.57.

\begin{table}[ht]
\centering
\caption{Mean absolute forecast errors over 1000 replications in Settings AO 1 to AO 4 (5\% additive outliers of size 100). Standard errors are given in brackets.}
\bigskip
\subfloat[Setting AO 1 (additive outliers, stationary data)]{
\begin{tabular}{rllll}
  \hline
 $h$ & ARIMA & LSTM & robARIMA & robLSTM \\ 
  \hline
1 & 4.94 (0.07) & 4.94 (0.06) & 1.04 (0.04) & 1.09 (0.04) \\ 
  2 & 4.99 (0.06) & 5.02 (0.06) & 1.12 (0.04) & 1.14 (0.05) \\ 
  10 & 4.85 (0.06) & 4.89 (0.06) & 1.42 (0.06) & 1.44 (0.06) \\ 
   \hline
\end{tabular}}

\subfloat[Setting AO 2 (additive outliers, nonstationary AR)]{
\begin{tabular}{rllll}
  \hline
 $h$ & ARIMA & LSTM & robARIMA & robLSTM \\ 
  \hline
1 & 4.92 (0.06) & 4.94 (0.05) & 1.23 (0.05) & 1.19 (0.05) \\ 
  2 & 5.09 (0.05) & 5.13 (0.05) & 1.23 (0.05) & 1.16 (0.05) \\ 
  10 & 4.93 (0.05) & 4.98 (0.05) & 1.18 (0.05) & 1.18 (0.05) \\ 
   \hline
\end{tabular}}

\subfloat[Setting AO 3 (additive outliers, nonstationary AR and trend)]{
\begin{tabular}{rllll}
  \hline
 $h$ & ARIMA & LSTM & robARIMA & robLSTM \\ 
  \hline
1 & 7.92 (0.06) & 7.85 (0.05) & 1.52 (0.08) & 1.20 (0.05) \\ 
  2 & 8.10 (0.05) & 8.02 (0.06) & 1.41 (0.06) & 1.20 (0.05) \\ 
  10 & 7.93 (0.05) & 7.92 (0.05) & 1.46 (0.06) & 1.20 (0.05) \\ 
   \hline
\end{tabular}}

\subfloat[Setting AO 4 (additive outliers, nonstationary AR, trend and variance)]{
\begin{tabular}{rllll}
  \hline
 $h$ & ARIMA & LSTM & robARIMA & robLSTM \\ 
  \hline
1 & 7.88 (0.07) & 7.80 (0.06) & 1.71 (0.07) & 1.38 (0.05) \\ 
  2 & 8.10 (0.06) & 8.00 (0.06) & 1.58 (0.06) & 1.36 (0.05) \\ 
  10 & 7.93 (0.04) & 7.94 (0.05) & 1.57 (0.05) & 1.16 (0.05) \\ 
   \hline
\end{tabular}}
\label{tab:res_additive}
\end{table}

\textbf{Additive outliers at the end (Table~\ref{tab:res_additive_end}).} When one of the outliers directly precedes the forecast origin, the short-term forecasts of ARIMA deteriorate further, for example to an MAE of 9.65 for $h = 2$ in Setting AOend 3. The errors of LSTM remain at the level of Setting AO. robLSTM performs practically as in Setting AO, so that an outlier at the end of the series causes no additional harm, while robARIMA is somewhat affected for short horizons (in Setting AOend 1, for example, 1.19 compared to 1.04 in Setting AO 1 for $h = 1$). For robLSTM this is due to the fact that the forecasts are computed from the cleaned series (see Section~\ref{sec:iterations}).

\begin{table}[ht]
\centering
\caption{Mean absolute forecast errors over 1000 replications in Settings AOend 1 to AOend 4 (5\% additive outliers of size 100, one of them at $t = T$). Standard errors are given in brackets.}
\bigskip

\subfloat[Setting AOend 1 (additive outliers at the end, stationary data)]{
\begin{tabular}{rllll}
  \hline
 $h$ & ARIMA & LSTM & robARIMA & robLSTM \\ 
  \hline
1 & 5.28 (0.11) & 4.94 (0.06) & 1.19 (0.06) & 1.16 (0.05) \\ 
  2 & 5.53 (0.12) & 5.02 (0.06) & 1.28 (0.06) & 1.25 (0.05) \\ 
  10 & 4.84 (0.06) & 4.91 (0.06) & 1.45 (0.06) & 1.45 (0.06) \\ 
   \hline
\end{tabular}}

\subfloat[Setting AOend 2 (additive outliers at the end, nonstationary AR)]{
\begin{tabular}{rllll}
  \hline
 $h$ & ARIMA & LSTM & robARIMA & robLSTM \\ 
  \hline
1 & 4.82 (0.10) & 4.94 (0.05) & 1.27 (0.05) & 1.19 (0.05) \\ 
  2 & 5.34 (0.11) & 5.12 (0.05) & 1.20 (0.05) & 1.16 (0.05) \\ 
  10 & 4.93 (0.05) & 4.98 (0.05) & 1.18 (0.05) & 1.18 (0.05) \\ 
   \hline
\end{tabular}}

\subfloat[Setting AOend 3 (additive outliers at the end, nonstationary AR and trend)]{
\begin{tabular}{rllll}
  \hline
 $h$ & ARIMA & LSTM & robARIMA & robLSTM \\ 
  \hline
1 & 9.03 (0.10) & 7.89 (0.05) & 1.41 (0.06) & 1.20 (0.05) \\ 
  2 & 9.65 (0.11) & 8.08 (0.05) & 1.38 (0.08) & 1.20 (0.05) \\ 
  10 & 7.93 (0.05) & 8.13 (0.06) & 1.48 (0.06) & 1.19 (0.05) \\ 
   \hline
\end{tabular}}

\subfloat[Setting AOend 4 (additive outliers at the end, nonstationary AR, trend and variance)]{
\begin{tabular}{rllll}
  \hline
 $h$ & ARIMA & LSTM & robARIMA & robLSTM \\ 
  \hline
1 & 9.12 (0.11) & 7.84 (0.06) & 1.69 (0.09) & 1.38 (0.05) \\ 
  2 & 9.93 (0.11) & 8.07 (0.06) & 1.59 (0.09) & 1.36 (0.05) \\ 
  10 & 7.93 (0.04) & 8.18 (0.06) & 1.71 (0.08) & 1.15 (0.04) \\ 
   \hline
\end{tabular}}
\label{tab:res_additive_end}
\end{table}

\textbf{Moderate additive outliers at the end (Table~\ref{tab:res_additive_mod}).} For outliers of moderate size the differences between the methods are smaller and depend more on the nonstationarity setting. ARIMA is still clearly affected, least so in Setting AOmod 2. In the stationary Setting AOmod 1 robLSTM is clearly better than LSTM for short horizons (1.14 compared to 1.59 for $h = 1$) and comparable to robARIMA. In Settings AOmod 2 to AOmod 4 the advantage of robLSTM over LSTM becomes smaller for short horizons, while for $h = 10$ it remains clear in Settings AOmod 3 and AOmod 4 (1.25 compared to 1.55 and 1.61 compared to 1.97). In these two settings robLSTM is the best method at all horizons. The smaller differences for short horizons are natural, as the size of the outliers is fixed while the variability of the process increases with the nonstationarity. In Setting 4 for example, $\sigma(t)$ reaches values up to 4.2, so that an outlier of size about 7 is then less than two times the scale of the innovations away from the regular observations and can hardly be identified by any method.

\begin{table}[ht]
\centering
\caption{Mean absolute forecast errors over 1000 replications in Settings AOmod 1 to AOmod 4 (5\% additive outliers of size $N(7,1)$, one of them at $t = T$). Standard errors are given in brackets.}
\bigskip

\subfloat[Setting AOmod 1 (moderate outliers at the end, stationary data)]{
\begin{tabular}{rllll}
  \hline
 $h$ & ARIMA & LSTM & robARIMA & robLSTM \\ 
  \hline
1 & 2.38 (0.04) & 1.59 (0.04) & 1.10 (0.04) & 1.14 (0.05) \\ 
  2 & 2.65 (0.05) & 1.71 (0.05) & 1.21 (0.05) & 1.28 (0.05) \\ 
  10 & 1.50 (0.06) & 1.71 (0.06) & 1.46 (0.06) & 1.47 (0.06) \\ 
   \hline
\end{tabular}}

\subfloat[Setting AOmod 2 (moderate outliers at the end, nonstationary AR)]{
\begin{tabular}{rllll}
  \hline
 $h$ & ARIMA & LSTM & robARIMA & robLSTM \\ 
  \hline
1 & 1.13 (0.04) & 1.12 (0.04) & 1.15 (0.05) & 1.09 (0.04) \\ 
  2 & 1.67 (0.05) & 1.17 (0.05) & 1.17 (0.05) & 1.14 (0.05) \\ 
  10 & 1.17 (0.05) & 1.18 (0.05) & 1.14 (0.05) & 1.14 (0.05) \\ 
   \hline
\end{tabular}}

\subfloat[Setting AOmod 3 (moderate outliers at the end, nonstationary AR and trend)]{
\begin{tabular}{rllll}
  \hline
 $h$ & ARIMA & LSTM & robARIMA & robLSTM \\ 
  \hline
1 & 2.93 (0.06) & 1.17 (0.04) & 1.27 (0.05) & 1.11 (0.04) \\ 
  2 & 5.04 (0.06) & 1.27 (0.05) & 1.41 (0.06) & 1.17 (0.05) \\ 
  10 & 3.67 (0.05) & 1.55 (0.05) & 1.48 (0.05) & 1.25 (0.05) \\ 
   \hline
\end{tabular}}

\subfloat[Setting AOmod 4 (moderate outliers at the end, nonstationary AR, trend and variance)]{
\begin{tabular}{rllll}
  \hline
 $h$ & ARIMA & LSTM & robARIMA & robLSTM \\ 
  \hline
1 & 3.04 (0.06) & 1.43 (0.05) & 1.51 (0.06) & 1.31 (0.05) \\ 
  2 & 4.73 (0.06) & 1.57 (0.05) & 1.73 (0.06) & 1.40 (0.05) \\ 
  10 & 3.46 (0.04) & 1.97 (0.05) & 1.74 (0.05) & 1.61 (0.05) \\ 
   \hline
\end{tabular}}
\label{tab:res_additive_mod}
\end{table}

\textbf{Heavy-tailed innovations (Table~\ref{tab:res_t}).} Under $t_2$-distributed innovations the robust methods have no advantage. ARIMA and robARIMA show the same pattern as for clean data, being best in the stationary Setting T 1 and falling behind with increasing nonstationarity. In Setting T 1 robLSTM is clearly worse than LSTM for short horizons (2.77 compared to 2.07 for $h = 1$), while in Settings T 2 to T 4 robLSTM and LSTM perform similarly, with a slight advantage for robLSTM at $h = 10$ in Setting T 4. Note that the standard errors are considerably larger in these settings. The weaker performance of robLSTM in Setting T 1 is as expected, since extreme values of the innovations are here a genuine part of the process and carry information about the following observations, which is partly removed by the cleaning.

\begin{table}[ht]
\centering
\caption{Mean absolute forecast errors over 1000 replications in Settings T 1 to T 4 ($t_2$-distributed innovations). Standard errors are given in brackets.}
\bigskip
\subfloat[Setting T 1 ($t_2$ innovations, stationary data)]{
\begin{tabular}{rllll}
  \hline
 $h$ & ARIMA & LSTM & robARIMA & robLSTM \\ 
  \hline
1 & 1.76 (0.10) & 2.07 (0.21) & 1.76 (0.10) & 2.77 (0.27) \\ 
  2 & 2.04 (0.11) & 2.35 (0.21) & 2.03 (0.11) & 2.88 (0.27) \\ 
  10 & 3.11 (0.17) & 3.44 (0.19) & 3.08 (0.17) & 3.26 (0.18) \\ 
   \hline
\end{tabular}}

\subfloat[Setting T 2 ($t_2$ innovations, nonstationary AR)]{
\begin{tabular}{rllll}
  \hline
 $h$ & ARIMA & LSTM & robARIMA & robLSTM \\ 
  \hline
1 & 2.64 (0.20) & 2.56 (0.26) & 2.72 (0.26) & 2.54 (0.26) \\ 
  2 & 2.61 (0.21) & 2.25 (0.11) & 2.53 (0.12) & 2.24 (0.11) \\ 
  10 & 2.13 (0.12) & 2.12 (0.11) & 2.11 (0.11) & 2.09 (0.11) \\ 
   \hline
\end{tabular}}

\subfloat[Setting T 3 ($t_2$ innovations, nonstationary AR and trend)]{
\begin{tabular}{rllll}
  \hline
 $h$ & ARIMA & LSTM & robARIMA & robLSTM \\ 
  \hline
1 & 3.33 (0.25) & 2.57 (0.26) & 3.13 (0.30) & 2.57 (0.26) \\ 
  2 & 3.12 (0.24) & 2.29 (0.11) & 2.78 (0.15) & 2.27 (0.11) \\ 
  10 & 3.44 (0.12) & 2.20 (0.12) & 2.75 (0.12) & 2.13 (0.11) \\ 
   \hline
\end{tabular}}

\subfloat[Setting T 4 ($t_2$ innovations, nonstationary AR, trend and variance)]{
\begin{tabular}{rllll}
  \hline
 $h$ & ARIMA & LSTM & robARIMA & robLSTM \\ 
  \hline
1 & 3.91 (0.29) & 3.12 (0.31) & 3.68 (0.40) & 2.98 (0.30) \\ 
  2 & 3.54 (0.24) & 2.64 (0.13) & 2.99 (0.15) & 2.57 (0.13) \\ 
  10 & 3.56 (0.11) & 2.33 (0.11) & 2.73 (0.12) & 2.10 (0.11) \\ 
   \hline
\end{tabular}}
\label{tab:res_t}
\end{table}

\subsection{Summary of the simulation results}
\label{sec:sim_summary}

The simulations show that standard LSTM forecasts are not robust to additive outliers, with errors several times larger than on clean data, and that the Huber loss alone does not solve this problem, while the combination with the robust standardization and the cleaning does. robLSTM performs practically as the standard LSTM on clean data, is robust to gross additive outliers also when they occur at the forecast origin, and is better than robust ARIMA when the data are nonstationary. Under heavy-tailed innovations, on the other hand, robLSTM has no advantage and can be clearly worse for stationary data. We therefore recommend the use of robLSTM when additive outliers are to be expected, while for heavy-tailed data without outliers the standard LSTM may be preferable. Further investigation is needed for outliers of varying sign and size, for patches of outliers, and for other types of contamination such as level shifts.

\section{Real data example}
\label{sec:real_data}
\label{sec:gefcom}

To illustrate robLSTM on real data, we consider the load track of the Global Energy Forecasting Competition 2012 \citep[GEFCom2012,][]{Hong2014GEF}, which is available in the R package \texttt{tscompdata} \citep{tscompdata}. The aim of this case study is to assess whether the gains in robustness seen in the simulations carry over to real data with strong daily cycles and nonstationarities. We compare robLSTM with the standard LSTM, as well as with ARIMA and robARIMA as classical benchmarks, on the original data and on a version contaminated by artificial additive outliers. To check that the robustification is not specific to the LSTM, we apply it also to gated recurrent units and temporal convolutional networks. The methods are evaluated by multi-step forecasts from many rolling forecast origins in each of the 20 zones, and further variants of the LSTM are used to separate the effects of the individual components of the robust procedure.

\subsection{GEFCom2012 dataset and contamination}

The dataset contains the hourly electricity demand of 20 zones of a US utility from 1 January 2004 to 30 June 2008, that is, 39,414 observations per zone. In the early part of the data eight weeks (1344 observations per zone) are missing, and these gaps were filled by linear interpolation. Each zone is modeled as a separate univariate time series. The series show clear daily cycles as well as further nonstationarities in trend. 

For each zone the models are fitted independently 100 times using different forecasting origins. Specifically, let the initial training period be $T_0=30654$, leaving 8760 hours (one year) of the series for evaluation.
For each zone the forecast origins $T_j=T_0+10j$, $j=0,\ldots,99$ are considered independently.
At each origin and each zone, every method is fitted separately to the expanding history up to $T_j$ and then used to forecast the next ten hours.

Besides the original data, we consider a contaminated version, in which 5\% of the observations are replaced by additive outliers of random sign. The contaminated observations are local outliers in nature: their size is five times a median absolute deviation of the day-to-day variability of the load at the same hour of the day. They are therefore small relative to the overall range of the series, which is dominated by the daily cycle and the trend, but clearly unusual compared to the values at the same hour on neighboring days. Such outliers cannot be detected by a simple global threshold on the load, yet they strongly distort the information contained in the input windows of a forecasting model. The contamination is applied to the observations used as model inputs, both in the training period and in the test period.

\begin{figure}
    \centering
    \begin{subfigure}[b]{0.5\linewidth}
        \centering
        \includegraphics[width=\linewidth]{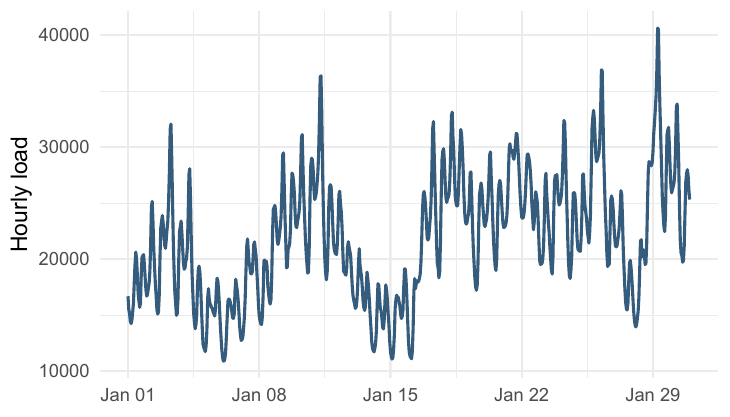}
        \caption{Original data.}
        \label{fig:gefcom_clean}
    \end{subfigure}%
    \begin{subfigure}[b]{0.5\linewidth}
        \centering
        \includegraphics[width=\linewidth]{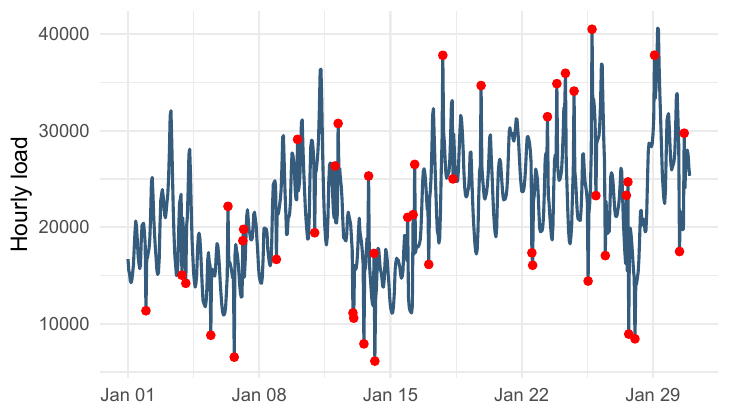}
        \caption{Contaminated data (5\% additive outliers).}
        \label{fig:gefcom_contaminated}
    \end{subfigure}
    \caption{Time series over January 2007 of the first zone in the GEFCom2012 dataset.}
    \label{fig:gefcom}
\end{figure}

Specifically, let $y_t$ denote the original load of a given zone at time $t$, and let $h(t)\in\{1,\ldots,24\}$ be its hourly position. For each hour $h=1,\ldots,24$, we form the differences between consecutive days at that hour,
\[
  \Delta_{h,k}=y_{h+24k}-y_{h+24(k-1)}, \qquad k=1,2,\ldots.
\]
For the fitting period ending at $T_j$, we retain only the differences for which both observations were originally observed rather than interpolated, and denote the set of their indices $k$ by $\mathcal K_h(T_j)$. The hour-specific scale is then
\begin{align}
  s_h(T_j) &= \frac{1}{\sqrt{2}}\,
    \operatorname{MAD}\!\left(\Delta_{h,k}:k\in\mathcal K_h(T_j)\right),
    \label{eq:gefcom_hourly_scale}
\end{align}
where $\operatorname{MAD}$ is the median absolute deviation about the sample median multiplied by 1.4826. The factor $1/\sqrt{2}$ accounts for the $\sqrt{2}$ increase in standard deviation when differencing independent observations with equal variance. From all $N=39{,}414$ positions, including interpolated ones, a set $I$ of $\operatorname{round}(0.05N)=1{,}971$ indices is sampled uniformly without replacement. For $t\in I$ we set
\begin{align}
  \tilde y_t &= y_t + 5\,s_{h(t)}(T_j)\,\epsilon_t,
  \qquad \epsilon_t\in\{-1,1\}, \label{eq:gefcom_contamination}
\end{align}
with independently sampled equiprobable signs, and $\tilde y_t=y_t$ for $t\notin I$. Figure~\ref{fig:gefcom} shows the clean and contaminated time series of January 2007 for zone 1.

\subsection{Model specifications}

Besides the LSTM we consider here two further neural network architectures, gated recurrent units \citep[GRU,][]{Cho2014} and temporal convolutional networks \citep[TCN,][]{BaiKolterKoltun2018}. All networks use an input window of $l = 28$ hours, are trained for one-step-ahead prediction with the Adam optimizer \citep{kingma2015adam}, and produce the multi-step forecasts recursively. The LSTM and GRU models have two hidden layers with 64 units each. The TCN has three residual blocks with 64 filters, kernel size 3 and dilation rates 1, 2 and 4, so that its receptive field covers the input window. For each architecture we compare the base model, fitted with the squared loss and without cleaning, with its robust version (robLSTM, robGRU and robTCN), which uses the median/MAD standardization, the Huber loss and one cleaning step as described in Section~\ref{sec:robust_lstm}. For LSTM we additionally consider a Huber-loss model without model-based cleaning, an MSE model whose fitting series is preprocessed with \texttt{forecast::tsclean}, and a second robust model with Hampel thresholds
$(k_1,k_2,k_3)=(3,4,5)$. 

The number of epochs is chosen for each method from $\{10, 20, 30, 40, 50\}$, based on the validation error on the last 100 training observations of one zone. The selected numbers of epochs are 20 for the LSTM, the LSTM with Huber loss, the LSTM with \texttt{tsclean}, for both versions of robLSTM and for robGRU, 30 for the GRU and the TCN, and 40 for robTCN. For the robust methods, the number of cleaning steps was chosen from $\{1, 7\}$ using the same validation data. One cleaning step gave a consistently lower validation error and is therefore used for all robust methods. In the validation phase, the models were also trained with and without regularization. In contrast to the simulations, the validation error was consistently lower with neither dropout nor L1 or L2 regularization, so no regularization is used in the final models. The training series are much longer than in the simulations (over $30{,}000$ compared to $T=1000$ training observations), which probably explains why less regularization is needed.

As classical benchmarks we use again ARIMA and robARIMA. Since the strong daily cycle of the series cannot be captured by low order ARIMA models, the daily component is first removed using the harmonic regression
\begin{align}
  \widehat\mu_d(t)
    &= \widehat\beta_1\sin(2\pi t/24)
       +\widehat\beta_2\cos(2\pi t/24), &
  y_c(t)&=y(t)-\widehat\mu_d(t).
  \label{eq:daily_component}
\end{align}
where the coefficients $\beta_{1}$ and $\beta_{2}$ are estimated by Huber regression \citep{Huber1964} on the possibly contaminated training data. The ARIMA models are then fitted to $y_c(t)$, and the daily component is added back to the forecasts. The ARIMA orders of the remaining series are selected by the function \texttt{auto.arima} of the R package \texttt{forecast} \citep{Rforecast} with its default maximal orders of five. robARIMA uses the same orders with coefficients estimated by \texttt{arima.rob}.

\subsection{Results}

For each horizon, forecast errors are divided by the standard deviation of the original fitting data for that zone and origin. The reported MSE and MAE are the squared and absolute scaled errors. For $h=1{:}10$, these errors are first averaged across the ten horizons within each run. Tables~\ref{tab:case_study_rolling} and~\ref{tab:case_study_rolling_median} report the means and medians of these run-level values, with standard deviations and MADs in brackets. Because forecast errors are heavy-tailed, means can be dominated by a few origins with very large errors, whereas medians describe the typical performance; we therefore look at both. All neural-network and ordinary ARIMA summaries use 2,000 runs per setting. robARIMA has 1,599 successful runs on the original data and 1,949 under contamination; failed runs that did not converge are excluded, so its reported errors are conditional on success and should be interpreted with caution.

\begin{table}[]
    \centering
    \caption{Mean scaled forecast errors for the 20 zones of the GEFCom2012 load data over 100 different forecast origins per zone. For each forecast origin and zone, the models were fitted independently. Mean MSE and MAE over the 2000 combinations of zones and origins are presented for $h = 1$: one-step-ahead forecasts and $h = 1{:}10$: average over the horizons 1 to 10, and their standard deviations are in brackets. Contaminated scenario has 5\% additive outliers as in (\ref{eq:gefcom_contamination}).}
\label{tab:case_study_rolling}
    \resizebox{\textwidth}{!}{
    \begin{tabular}{lllll}
  \hline
 & \multicolumn{2}{c}{$h = 1$} & \multicolumn{2}{c}{$h = 1{:}10$} \\
Method & MSE & MAE & MSE & MAE \\
  \hline
  \multicolumn{5}{l}{\textit{Original (clean) data}} \\
  ARIMA (seasonal) & 0.0672 (0.2528) & 0.1691 (0.1966) & 0.6186 (0.7319) & 0.5950 (0.3371) \\
  robARIMA (seasonal) & 0.0735 (0.3275) & 0.1533 (0.2237) & 0.8974 (1.2367) & 0.6815 (0.4457) \\
  LSTM & 0.0313 (0.1698) & 0.1027 (0.1441) & 0.2126 (0.5042) & 0.3069 (0.2441) \\
  LSTM (Huber loss) & 0.0306 (0.1580) & 0.1035 (0.1409) & 0.2242 (0.5617) & 0.3103 (0.2540) \\
  LSTM (tsclean) & 0.0491 (0.3470) & 0.1118 (0.1914) & 0.2161 (0.5185) & 0.3083 (0.2506) \\
  robLSTM & 0.0737 (0.5957) & 0.1276 (0.2397) & 0.2313 (0.6255) & 0.3094 (0.2711) \\
  robLSTM (k1 = 3) & 0.0669 (0.5620) & 0.1180 (0.2302) & 0.2336 (0.6241) & 0.3101 (0.2679) \\
  GRU & 0.0294 (0.1618) & 0.0960 (0.1421) & 0.2128 (0.5396) & 0.3024 (0.2500) \\
  robGRU & 0.0759 (0.6136) & 0.1254 (0.2454) & 0.2523 (0.6876) & 0.3188 (0.2852) \\
  TCN & 0.0286 (0.1878) & 0.0943 (0.1403) & 0.2243 (0.5558) & 0.3043 (0.2599) \\
  robTCN & 0.0526 (0.4515) & 0.1090 (0.2018) & 0.2119 (0.5492) & 0.2952 (0.2590) \\
  \hline
  \multicolumn{5}{l}{\textit{Contaminated data (5\%)}} \\
  ARIMA (seasonal) & 0.2084 (0.5604) & 0.3254 (0.3203) & 0.6888 (1.0774) & 0.6296 (0.4015) \\
  robARIMA (seasonal) & 0.3740 (1.5019) & 0.3256 (0.5178) & 1.4028 (2.3783) & 0.8744 (0.6160) \\
  LSTM & 0.0884 (0.4373) & 0.1734 (0.2417) & 0.3449 (0.7350) & 0.3941 (0.3196) \\
  LSTM (Huber loss) & 0.0839 (0.5032) & 0.1599 (0.2415) & 0.3278 (0.6558) & 0.3891 (0.3050) \\
  LSTM (tsclean) & 0.0850 (0.4044) & 0.1731 (0.2347) & 0.3170 (0.6134) & 0.3842 (0.3024) \\
  robLSTM & 0.0886 (0.6790) & 0.1444 (0.2603) & 0.2379 (0.6569) & 0.3131 (0.2810) \\
  robLSTM (k1 = 3) & 0.0847 (0.6802) & 0.1343 (0.2582) & 0.2273 (0.6319) & 0.3042 (0.2747) \\
  GRU & 0.0718 (0.3874) & 0.1588 (0.2159) & 0.5244 (0.9216) & 0.4919 (0.3745) \\
  robGRU & 0.0901 (0.7136) & 0.1398 (0.2658) & 0.2608 (0.7440) & 0.3350 (0.2904) \\
  TCN & 0.1078 (0.4461) & 0.2146 (0.2485) & 0.6466 (2.0159) & 0.5444 (0.4253) \\
  robTCN & 0.0704 (0.6177) & 0.1327 (0.2297) & 0.2506 (0.6160) & 0.3256 (0.2810) \\
  \hline
\end{tabular}}
\end{table}

\begin{table}[]
    \centering
    \caption{Median scaled forecast errors for the 20 zones of the GEFCom2012 load data over for 100 different forecast origins per zone. For each forecast origin and zone, the models were fitted independently. Median MSE and MAE over the 2000 combinations of zones and origins are presented for $h = 1$: one-step-ahead forecasts and $h = 1{:}10$: average over the horizons 1 to 10, and their MADs are in brackets. Contaminated scenario has 5\% additive outliers as in (\ref{eq:gefcom_contamination}).}
\label{tab:case_study_rolling_median}
    \resizebox{\textwidth}{!}{
    \begin{tabular}{lllll}
  \hline
 & \multicolumn{2}{c}{$h = 1$} & \multicolumn{2}{c}{$h = 1{:}10$} \\
Method & MSE & MAE & MSE & MAE \\
  \hline
  \multicolumn{5}{l}{\textit{Original (clean) data}} \\
  ARIMA (seasonal) & 0.0133 (0.0183) & 0.1154 (0.1015) & 0.3732 (0.3454) & 0.5156 (0.2818) \\
  robARIMA (seasonal) & 0.0063 (0.0090) & 0.0796 (0.0842) & 0.5035 (0.5613) & 0.5698 (0.3975) \\
  LSTM & 0.0037 (0.0051) & 0.0604 (0.0590) & 0.0783 (0.0881) & 0.2400 (0.1654) \\
  LSTM (Huber loss) & 0.0040 (0.0056) & 0.0631 (0.0612) & 0.0792 (0.0899) & 0.2396 (0.1631) \\
  LSTM (tsclean) & 0.0038 (0.0053) & 0.0616 (0.0603) & 0.0781 (0.0882) & 0.2401 (0.1703) \\
  robLSTM & 0.0040 (0.0057) & 0.0631 (0.0645) & 0.0773 (0.0888) & 0.2298 (0.1645) \\
  robLSTM (k1 = 3) & 0.0035 (0.0050) & 0.0594 (0.0577) & 0.0802 (0.0920) & 0.2334 (0.1648) \\
  GRU & 0.0032 (0.0045) & 0.0565 (0.0536) & 0.0755 (0.0883) & 0.2288 (0.1618) \\
  robGRU & 0.0038 (0.0054) & 0.0613 (0.0630) & 0.0787 (0.0896) & 0.2334 (0.1614) \\
  TCN & 0.0033 (0.0046) & 0.0572 (0.0564) & 0.0768 (0.0892) & 0.2325 (0.1671) \\
  robTCN & 0.0032 (0.0044) & 0.0563 (0.0554) & 0.0714 (0.0810) & 0.2232 (0.1571) \\
  \hline
  \multicolumn{5}{l}{\textit{Contaminated data (5\%)}} \\
  ARIMA (seasonal) & 0.0580 (0.0752) & 0.2408 (0.1917) & 0.3813 (0.3653) & 0.5400 (0.3023) \\
  robARIMA (seasonal) & 0.0163 (0.0237) & 0.1277 (0.1499) & 0.8078 (0.8804) & 0.7464 (0.4950) \\
  LSTM & 0.0105 (0.0149) & 0.1023 (0.1066) & 0.1311 (0.1465) & 0.3047 (0.2071) \\
  LSTM (Huber loss) & 0.0080 (0.0113) & 0.0893 (0.0905) & 0.1292 (0.1468) & 0.3027 (0.2042) \\
  LSTM (tsclean) & 0.0106 (0.0151) & 0.1032 (0.1014) & 0.1243 (0.1410) & 0.2975 (0.2068) \\
  robLSTM & 0.0057 (0.0081) & 0.0753 (0.0772) & 0.0755 (0.0856) & 0.2321 (0.1594) \\
  robLSTM (k1 = 3) & 0.0050 (0.0071) & 0.0704 (0.0705) & 0.0702 (0.0796) & 0.2229 (0.1581) \\
  GRU & 0.0099 (0.0138) & 0.0996 (0.0960) & 0.2099 (0.2415) & 0.3797 (0.2629) \\
  robGRU & 0.0051 (0.0073) & 0.0715 (0.0754) & 0.0907 (0.1026) & 0.2554 (0.1786) \\
  TCN & 0.0223 (0.0309) & 0.1492 (0.1407) & 0.2641 (0.2920) & 0.4319 (0.2868) \\
  robTCN & 0.0057 (0.0082) & 0.0755 (0.0761) & 0.0821 (0.0950) & 0.2422 (0.1707) \\
  \hline
\end{tabular}}
\end{table}

\begin{table}[]
    \centering
    \caption{Proportion of paired runs where robust method is better than their non-robust counterpart. Unadjusted two-sided clustered p-value is presented in brackets.}
\label{tab:case_study_proportions}
    \resizebox{\textwidth}{!}{
    \begin{tabular}{lllll}
  \hline
 & \multicolumn{2}{c}{$h = 1$} & \multicolumn{2}{c}{$h = 1{:}10$} \\
Method & MSE & MAE & MSE & MAE \\
  \hline
  \multicolumn{5}{l}{\textit{Original (clean) data}} \\
  robLSTM vs LSTM & 0.4640 ($p=0.0081$) & 0.4640 ($p=0.0081$) & 0.5130 ($p=0.3969$) & 0.5115 ($p=0.4480$) \\
  robLSTM (k1 = 3) vs LSTM & 0.5095 ($p=0.4790$) & 0.5095 ($p=0.4790$) & 0.5055 ($p=0.7662$) & 0.5145 ($p=0.3912$) \\
  robGRU vs GRU & 0.4370 ($p<0.0001$) & 0.4370 ($p<0.0001$) & 0.4710 ($p=0.1349$) & 0.4750 ($p=0.1599$) \\
  robTCN vs TCN & 0.4945 ($p=0.6393$) & 0.4945 ($p=0.6393$) & 0.5120 ($p=0.4140$) & 0.5065 ($p=0.6432$) \\
  \hline
  \multicolumn{5}{l}{\textit{Contaminated data (5\%)}} \\
  robLSTM vs LSTM & 0.6155 ($p<0.0001$) & 0.6155 ($p<0.0001$) & 0.6625 ($p<0.0001$) & 0.6540 ($p<0.0001$) \\
  robLSTM (k1 = 3) vs LSTM & 0.6465 ($p<0.0001$) & 0.6465 ($p<0.0001$) & 0.6770 ($p<0.0001$) & 0.6685 ($p<0.0001$) \\
  robGRU vs GRU & 0.6085 ($p<0.0001$) & 0.6085 ($p<0.0001$) & 0.6975 ($p<0.0001$) & 0.6910 ($p<0.0001$) \\
  robTCN vs TCN & 0.6950 ($p<0.0001$) & 0.6950 ($p<0.0001$) & 0.7645 ($p<0.0001$) & 0.7670 ($p<0.0001$) \\
  \hline
\end{tabular}}
\end{table}

Table~\ref{tab:case_study_proportions} reports, for paired runs, the proportion in which the robust network has strictly lower error than its MSE-trained counterpart. Ties count as non-wins in the proportion. The parenthesized $p$-values come from a two-sided exact zone-clustered sign-flip test. For a given error measure, let $e^{R}_{z,j}$ and $e^{B}_{z,j}$ denote the robust and baseline errors in zone $z$ at origin $j$. The number of wins minus losses within zone $z$ is
\begin{align}
  D_z &= \sum_{j=0}^{99}
    \left[\mathbf{1}\!\left(e^{R}_{z,j}<e^{B}_{z,j}\right)
          -\mathbf{1}\!\left(e^{R}_{z,j}>e^{B}_{z,j}\right)\right],
\end{align}
where $\mathbf{1}$ is an indicator function. The test applies one sign flip to each zone's entire set of paired origins and compares the absolute sum of the flipped $D_z$ values with the observed absolute sum. Thus,
\begin{align}
  p &= \frac{1}{2^{20}}
  \sum_{\boldsymbol{\xi}\in\{-1,1\}^{20}}
  \mathbf{1}\!\left(
    \left|\sum_{z=1}^{20}\xi_z D_z\right|
    \geq
    \left|\sum_{z=1}^{20}D_z\right|
  \right).
\end{align}
The test assumes independent zones and exchangeability of the two method labels within each zone under the null. The $p$-values are unadjusted for multiple comparisons. All network comparisons have 2,000 finite pairs per setting.

Averaged over the ten horizons, all neural networks perform practically equally, with mean MAEs between 0.295 and 0.319 and median MAEs between 0.223 and 0.240. robTCN has the smallest errors on all four mean and median measures. The ARIMA models are clearly worse, with mean MAEs of 0.595 (ARIMA) and 0.682 (robARIMA) even after removal of the daily component. Robustification costs nothing at these horizons: the robust network wins in between 47\% and 51\% of the paired runs, and none of the differences is significant ($p\ge 0.13$).

For the one-step-ahead forecasts, the robust versions have higher mean errors than the base models, with MAEs of 0.128 compared to 0.103 for the LSTM, 0.125 compared to 0.096 for the GRU and 0.109 compared to 0.094 for the TCN. This difference is driven by a few origins rather than by a general loss of accuracy. The standard deviations, in particular for the MSE, are considerably larger for the robust versions, and the medians are nearly identical. Accordingly, the robust network is better in 46\% (LSTM), 44\% (GRU) and 49\% (TCN) of the paired runs. This is a small disadvantage, which is detectable for robLSTM and robGRU, but only the latter remains significant after a Bonferroni correction for the comparisons in Table~\ref{tab:case_study_proportions}. A closer inspection showed that the large errors occur at origins where the end of the training period or the beginning of the test period contains a sudden change of the level. The cleaning then treats the first observations after the change as outliers and pulls them back towards the old level, so that the forecasts are based on a level which is no longer valid. This is the price for the robustness against additive outliers, and it is similar to what we observed for heavy-tailed innovations in Section~\ref{sec:main_simulations}. With the Hampel thresholds $(3,4,5)$ this price is even smaller: robLSTM ($k_1=3$) is better than the LSTM in 51\% of the runs ($p=0.48$) and has a slightly lower median MAE (0.059 vs.\ 0.060).

Under contamination the picture is very clear. The base networks deteriorate strongly. For the average over ten horizons, their mean MAE increases from 0.307 to 0.394 for the LSTM, from 0.302 to 0.492 for the GRU and from 0.304 to 0.544 for the TCN, and the median MAEs increase by 27\%, 66\% and 86\%, respectively. The robust versions, in contrast, are almost unaffected, with mean MAEs of 0.313, 0.335 and 0.326 (compared to 0.309, 0.319 and 0.295 on the original data). Their median MAEs of 0.232, 0.255 and 0.242 are close to those which the base networks achieve on the \emph{clean} data (0.240, 0.229 and 0.233). Relative to the base networks, the robust versions reduce the mean MAE by 21\% (LSTM), 32\% (GRU) and 40\% (TCN), and the median MSE by 42\%, 57\% and 69\%. The paired comparisons confirm this: for the ten-step forecasts the robust network is better in 65\% to 77\% of the runs, for every architecture and both error measures, with all $p<0.0001$. These results remain significant after the Bonferroni correction.

The one-step-ahead forecasts show the same pattern, with one qualification. The robust versions have clearly lower median errors (median MSE 0.006, 0.005 and 0.006 against 0.011, 0.010 and 0.022 for the LSTM, GRU and TCN) and are better in 61\% to 70\% of the paired runs. In the mean MSE, the comparison is mixed (robLSTM and LSTM are on par, robGRU is somewhat worse and robTCN is clearly better than its base model), and the standard deviations of the robust versions are again larger. As on the original data, this reflects a few origins with very large errors and not a typical loss of accuracy.

The comparison with the partially robust LSTM variants shows that both the robust loss and the model-based cleaning of the inputs are needed. The Huber loss alone reduces the one-step-ahead error (mean MAE 0.160 vs.\ 0.173 for the LSTM, median MAE 0.089 vs.\ 0.102), but remains clearly behind robLSTM (0.144 and 0.075). For the ten-step forecasts it brings almost no improvement (mean MAE 0.389 vs.\ 0.394, compared to 0.313 for robLSTM). Hence the cleaning of the inputs matters in particular for multi-step forecasts, where contaminated inputs are propagated through the recursive forecasts. Preprocessing the fitting series with \texttt{tsclean} is hardly helpful for outliers of this small magnitude with respect to the marginal distribution of the data. The performance is similar to the plain LSTM on contaminated data, and on the original data it increases the mean one-step MSE from 0.031 to 0.049. The results are not sensitive to the Hampel thresholds. The variant with $k_1 = 3, k_2 = 4, k_3= 5$ is slightly better than the default for the one-step forecasts and under contamination (mean MAE 0.304 and median MAE 0.223 for $h=1{:}10$), and it beats the LSTM in 67\% to 68\% of the runs.

Overall, the example shows that the robustification of Section~\ref{sec:robust_lstm} can be applied without changes to other architectures and that it is clearly beneficial. Under contamination, the robust versions of all three architectures keep the accuracy they have on clean data, while the base models lose between one quarter and almost nine tenths of it in median MAE; the robust versions win 61\% to 77\% of the paired comparisons, with $p<0.0001$ throughout. On clean data, the robust versions are statistically indistinguishable from the base models for the longer horizons. They can give poor one-step-ahead forecasts at a few origins after sudden level changes, as the cleaning is designed for isolated outliers and not for level shifts, but their typical one-step performance is almost unchanged. The price of robustness is thus small and confined to rare situations, while the gain under contamination is large and consistent.

\section{Outlier detection}
\label{sec:outlier_detection}

A robust forecast yields an outlier detection rule as a by-product, since observations which are far from their one-step-ahead predictions are natural candidates for outliers. Such prediction based rules are widely used with LSTM models (see Section~\ref{sec:related_work}), but when the network is fitted with the squared loss to a contaminated series, the outliers affect both the fit and the input windows of the following predictions. This can lead to masking, when outliers are predicted well and are therefore not flagged, and to swamping, when regular observations following an outlier are predicted poorly and are therefore flagged. In this section we describe the detection rule based on robLSTM and compare it with other methods on the synthetic benchmark data of \citet{LaiEtAl2021}.

\subsection{Detection rule}
\label{sec:detection_rule}

After the last iteration of the procedure of Section~\ref{sec:iterations}, the final model is used to compute the one-step-ahead predictions $\hat y_t$ of all observations from the final cleaned series. The prediction errors $e_t = y_t - \hat y_t$ are, as in the cleaning, computed with respect to the standardized observed series, and their scale $\hat\sigma$ is estimated by the MAD (\ref{eq:sigma_hat}). An observation is then flagged as an outlier if
\begin{align}
    \frac{|e_t|}{\hat\sigma} > c,
    \label{eq:detection_rule}
\end{align}
where we use $c = 3$. Note that the cutoff is larger than the value $k_1 = 2$ from which on the cleaning starts, so that the cleaning is more liberal than the flagging. Since the predictions are computed from the cleaned series, an outlier does not enter the input windows of the following predictions, which reduces swamping, and since the model is fitted robustly, the outliers themselves are not well predicted, which reduces masking.

The first $l$ observations of the series cannot be predicted, as no complete input window is available for them. To be able to flag also these observations, robLSTM is first fitted to the time-reversed series, and the fitted model is used to backcast $l$ values preceding $y_1$. These backcasts are added to the beginning of the series, and robLSTM is then fitted to the extended series, so that prediction errors are available for all observations $y_1, \dots, y_T$. 
%Note that the backcasts are only used as inputs and are themselves not tested.
The detection rule is implemented in the function \texttt{detect\_outliers} of the R package \texttt{robDeepTS}, which accompanies this paper and contains also the robust versions of the LSTM, GRU and TCN models.

\subsection{Benchmark data and competing methods}
\label{sec:detection_setup}

\begin{figure}
    \centering
    \includegraphics[width=1\linewidth]{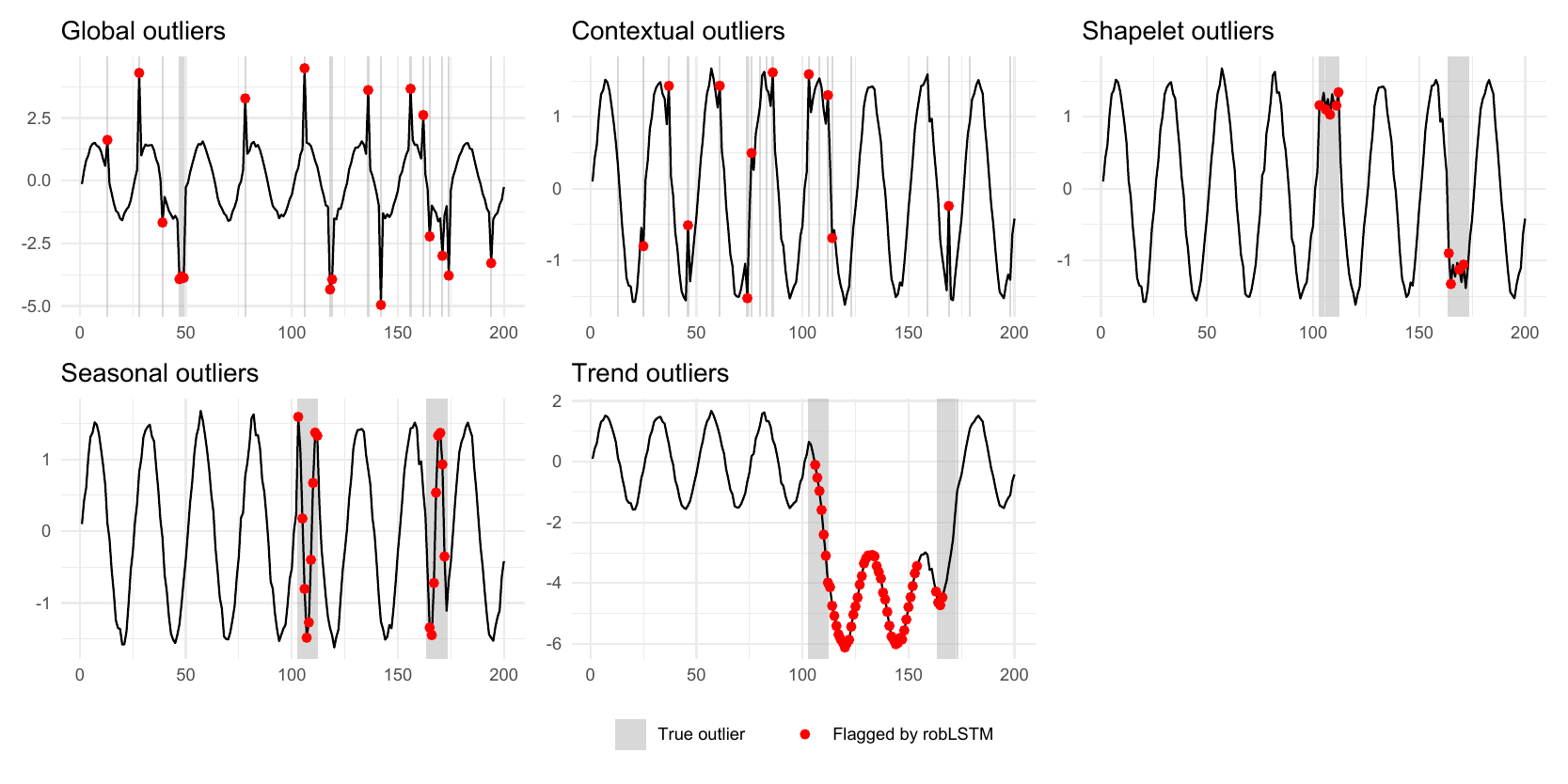}
    \caption{The true outliers (gray shaded areas) and the outliers flagged by robLSTM (red dots) on synthetic benchmark data of \citet{LaiEtAl2021} with 10\% outliers of each type.}
\label{fig:flagged}
\end{figure}

We use the synthetic univariate benchmark data of \citet{LaiEtAl2021}, which are available at \url{https://github.com/datamllab/tods/tree/benchmark}. They contain two types of point outliers, global and contextual outliers, and three types of pattern outliers, shapelet, seasonal and trend outliers, see Figure~\ref{fig:flagged}. For each type there is one series of length 200 for each of the outlier proportions 5\%, 10\%, 15\% and 20\%, that is, with 10 to 40 outliers.

For robLSTM we use the architecture of Section~\ref{sec:sim_settings} with an input window of length $l = 25$ and seven cleaning steps. Since the series are much shorter than in the simulations, the model is trained for 40 epochs in each round instead of 20, that is, for 320 epochs in total. As competitors we consider first the methods used also for forecasting. The standard LSTM uses the same architecture and the same backcasting, uses mean/standard deviation standardization, the squared loss and no cleaning, and it is trained for 320 epochs. For a fair comparison its prediction errors are scaled by the MAD as well, and the rule (\ref{eq:detection_rule}) with $c = 3$ is used. ARIMA models are selected by the function \texttt{auto.arima} of the R package \texttt{forecast} \citep{Rforecast} with maximal orders 25 for the autoregressive and 5 for the moving average part, and outliers are again flagged by (\ref{eq:detection_rule}) using the MAD of the residuals. robARIMA uses the same  autoregressive and moving average orders, but without differencing, and the outliers are taken from the outlier detection which is built into the function \texttt{arima.rob} \citep{robustarima}. Finally, we report the results of four methods from the benchmark study of \citet{LaiEtAl2021}, an autoregressive model (AR), gradient boosted regression trees (GBRT), the one-class support vector machine (OCSVM) and its version applied to the differenced series ($\Delta$OCSVM).

As measures of performance we use, following \citet{LaiEtAl2021}, the precision, the recall and the F1 score
\begin{align}
    \text{F1} = \frac{2 \times \text{Precision} \times \text{Recall}}{\text{Precision} + \text{Recall}},
\end{align}
where the precision is the proportion of true outliers among the flagged observations and the recall the proportion of flagged observations among the true outliers.
To account for the variation due to the random initialization of the networks, LSTM and robLSTM are fitted with ten different seeds, and we report the mean of the precision, recall and F1 scores over the seeds.

\subsection{Results}
\label{sec:detection_results}

The results are given in Table~\ref{tab:outlier_detection}, and the outliers flagged by robLSTM are presented in Figure~\ref{fig:flagged}. For global outliers, robLSTM detects all outliers with at most a few false alarms over all ten seeds for all four outlier proportions, with F1 scores between 0.98 and 1.00. The non-robust methods LSTM and ARIMA perform well for 5\% outliers but become clearly worse with increasing proportion of outliers, for example with F1 scores of 0.66 and 0.71 for 20\% outliers, which is the masking effect described above. For contextual outliers, which are only outlying relative to their neighbors, robLSTM has a very high precision but misses some of the outliers: it has the best F1 score for 5\% and 15\% outliers, is on par with LSTM for 10\%, while it loses to robARIMA for 20\%. Both robust methods are better than their non-robust counterparts for 15\% and 20\% outliers, where the differences are largest, and robLSTM is clearly better than the methods of \citet{LaiEtAl2021} up to 15\% outliers, while for 20\% it is on par with them. For seasonal outliers, robLSTM is the best method, or tied with robARIMA, for the proportions 10\% to 20\%, with F1 scores between 0.82 and 0.90, while robARIMA is best for 5\% but breaks down for 20\%.

For the pattern outliers of the shapelet and trend type, robLSTM is, however, not competitive. For shapelet outliers it again has a high precision but a low recall, and it is clearly behind AR and behind GBRT for all proportions, most clearly for 5\% outliers, although it is better than the standard LSTM throughout. For trend outliers, robLSTM has a low precision for the proportions up to 15\%, that is, it flags many regular observations, and, like LSTM, ARIMA and robARIMA, it fails almost completely for 20\% outliers. Figure~\ref{fig:flagged} shows the reason for 10\% trend outliers: robLSTM detects the drop at about $t = 105$, but then flags practically all observations up to about $t = 155$, where the series remains on the shifted level, and of the return to the original level around $t = 165$ to $t = 172$ it flags only the first few observations. Once the series has moved to a new level, the cleaning pulls the following observations back towards the old one, which is the same behavior as after the level changes in Section~\ref{sec:gefcom}. This is not surprising, as robLSTM is designed for isolated additive outliers. A pattern outlier consists of a sequence of consecutive observations, and once the beginning of the sequence has been seen, the following observations are partly predictable from it, so that only some of them have large prediction errors. Moreover, a trend outlier changes the level of the series for a longer period. Rules which flag observations with large one-step-ahead prediction errors, robust or not, are thus naturally better suited for point outliers than for pattern outliers.

\begin{table}[ht!]
\centering

\caption{Precision, recall and F1 score of the outlier detection for the synthetic benchmark data of \citet{LaiEtAl2021}, for each outlier type and the outlier proportions 5\%, 10\%, 15\% and 20\%. For LSTM and robLSTM, means over ten seeds are given, with standard deviations in brackets. The results for AR, GBRT, OCSVM and $\Delta$OCSVM are taken from \citet{LaiEtAl2021}. The best F1 score in each column is in bold.}
\resizebox{1\textwidth}{!}{
\subfloat[Global outliers]{
\begin{tabular}{rllllllllllll}
  \hline
 & & 5\% & & & 10\% & & & 15\% & & & 20\% & \\
 & Precision & Recall & F1 & Precision & Recall & F1 & Precision & Recall & F1 & Precision & Recall & F1 \\ 
\hline
$\text{robLSTM}$ & 0.95 (0.05) & 1.00 (0.00) & 0.98 (0.03) & 0.97 (0.03) & 1.00 (0.00) & \textbf{0.99} (0.01) & 1.00 (0.00) & 1.00 (0.00) & \textbf{1.00} (0.00) & 1.00 (0.00) & 1.00 (0.00) & \textbf{1.00} (0.00) \\
  LSTM & 0.89 (0.20) & 1.00 (0.00) & 0.93 (0.15) & 0.85 (0.11) & 0.93 (0.10) & 0.88 (0.07) & 0.93 (0.09) & 0.84 (0.11) & 0.88 (0.07) & 0.97 (0.03) & 0.53 (0.21) & 0.66 (0.22) \\  
  ARIMA & 1.00 & 1.00 & \textbf{1.00} & 0.75 & 1.00 & 0.86 & 0.95 & 0.64 & 0.77 & 0.95 & 0.57 & 0.71 \\ 
  robARIMA & 0.91 & 1.00 & 0.95 & 0.90 & 1.00 & 0.95 & 0.93 & 1.00 & 0.97 & 0.79 & 0.92 & 0.85 \\ 
  AR & 1.00 & 1.00 & \textbf{1.00} & 0.89 & 0.96 & 0.92 & 0.86 & 0.89 & 0.88 & 0.84 & 0.86 & 0.85 \\
  GBRT & 0.80 & 0.80 & 0.80 & 0.80 & 0.89 & 0.92 & 0.84 & 0.70 & 0.75 & 0.65 & 0.70 & 0.68 \\
OCSVM & 0.90 & 0.90 & 0.90 & 0.94 & 0.89 & 0.92 & 0.96 & 0.89 & 0.93 & 0.97 & 0.92 & 0.95 \\
$\Delta$OCSVM & 0.10 & 0.10 & 0.10 & 0.20 & 0.22 & 0.21 & 0.30 & 0.32 & 0.31 & 0.28 & 0.30 & 0.29 \\
   \hline
\end{tabular}}}

\resizebox{1\textwidth}{!}{
\subfloat[Contextual outliers]{
\begin{tabular}{rllllllllllll}
  \hline
 & & 5\% & & & 10\% & & & 15\% & & & 20\% & \\
 & Precision & Recall & F1 & Precision & Recall & F1 & Precision & Recall & F1 & Precision & Recall & F1 \\ 
\hline
$\text{robLSTM}$ & 0.99 (0.04) & 0.63 (0.08) & \textbf{0.77} (0.06) & 0.98 (0.05) & 0.55 (0.04) & 0.70 (0.03) & 0.99 (0.02) & 0.62 (0.06) & \textbf{0.76} (0.04) & 1.00 (0.01) & 0.49 (0.10) & 0.65 (0.10) \\
  LSTM & 1.00 (0.00) & 0.62 (0.11) & 0.76 (0.08) & 1.00 (0.00) & 0.55 (0.04) & \textbf{0.71} (0.03) & 1.00 (0.00) & 0.54 (0.08) & 0.70 (0.07) & 1.00 (0.00) & 0.43 (0.07) & 0.60 (0.06) \\
  ARIMA & 0.42 & 0.80 & 0.55 & 0.69 & 0.58 & 0.63 & 0.78 & 0.50 & 0.61 & 0.92 & 0.32 & 0.47 \\ 
  robARIMA & 0.53 & 0.80 & 0.64 & 0.45 & 0.74 & 0.56 & 0.69 & 0.79 & 0.73 & 0.96 & 0.71 & \textbf{0.82} \\
  AR & 0.40 & 0.40 & 0.40 & 0.58 & 0.55 & 0.56 & 0.58 & 0.71 & 0.64 & 0.61 & 0.67 & 0.64 \\
  GBRT & 0.50 & 0.50 & 0.50 & 0.50 & 0.53 & 0.51 & 0.53 & 0.57 & 0.55 & 0.58 & 0.61 & 0.59 \\
OCSVM & 0.00 & 0.00 & 0.00 & 0.00 & 0.00 & 0.00 & 0.05 & 0.08 & 0.06  & 0.08 & 0.11 & 0.10 \\
$\Delta$OCSVM & 0.00 & 0.00 & 0.00 & 0.50 & 0.50 & 0.50 & 0.50 & 0.63 & 0.56 & 0.56 & 0.68 & 0.62 \\
   \hline
\end{tabular}}}

\resizebox{1\textwidth}{!}{
\subfloat[Shapelet outliers]{
\begin{tabular}{rllllllllllll}
  \hline
 & & 5\% & & & 10\% & & & 15\% & & & 20\% & \\
 & Precision & Recall & F1 & Precision & Recall & F1 & Precision & Recall & F1 & Precision & Recall & F1 \\ 
\hline
$\text{robLSTM}$ & 1.00 (0.00) & 0.30 (0.11) & 0.45 (0.13) & 1.00 (0.00) & 0.31 (0.11) & 0.46 (0.14) & 1.00 (0.00) & 0.36 (0.08) & 0.52 (0.09) & 1.00 (0.00) & 0.37 (0.06) & 0.54 (0.06) \\ 
LSTM & 0.98 (0.06) & 0.27 (0.09) & 0.41 (0.11) & 1.00 (0.00) & 0.23 (0.12) & 0.36 (0.15) & 0.95 (0.06) & 0.30 (0.10) & 0.45 (0.10) & 0.96 (0.06) & 0.34 (0.08) & 0.49 (0.09) \\
ARIMA & 0.75 & 0.30 & 0.43 & 0.78 & 0.35 & 0.48 & 1.00 & 0.46 & 0.63 & 1.00 & 0.32 & 0.49 \\
robARIMA & 0.67 & 0.20 & 0.31 & 0.70 & 0.35 & 0.47 & 0.90 & 0.38 & 0.53 & 0.88 & 0.41 & 0.56 \\ 
AR & 0.70 & 0.70 & 0.70 & 0.63 & 0.63 & \textbf{0.63} & 0.65 & 0.68 & \textbf{0.67} & 0.71 & 0.71 & \textbf{0.71} \\
GBRT & 0.90 & 0.90 & \textbf{0.90} & 0.60 & 0.60 & 0.60 & 0.57 & 0.71 & 0.63 & 0.53 & 0.62 & 0.57 \\
OCSVM & 0.20 & 0.20 & 0.20 & 0.25 & 0.26 & 0.26 & 0.26 & 0.29 & 0.28 & 0.40 & 0.42 & 0.41 \\
$\Delta$OCSVM & 0.10 & 0.10 & 0.10 & 0.20 & 0.21 & 0.21 & 0.27 & 0.29 & 0.28 & 0.33 & 0.34 & 0.33 \\
   \hline
\end{tabular}}}

\resizebox{1\textwidth}{!}{
\subfloat[Seasonal outliers]{
\begin{tabular}{rllllllllllll}
  \hline
 & & 5\% & & & 10\% & & & 15\% & & & 20\% & \\
 & Precision & Recall & F1 & Precision & Recall & F1 & Precision & Recall & F1 & Precision & Recall & F1 \\ 
\hline
$\text{robLSTM}$ & 0.97 (0.05) & 0.75 (0.05) & 0.84 (0.03) & 1.00 (0.00) & 0.82 (0.05) & \textbf{0.90} (0.03) & 0.99 (0.02) & 0.76 (0.03) & \textbf{0.86} (0.02) & 0.99 (0.02) & 0.71 (0.03) & \textbf{0.82} (0.02) \\
LSTM & 0.69 (0.23) & 0.64 (0.07) & 0.65 (0.13) & 0.94 (0.11) & 0.55 (0.10) & 0.68 (0.07) & 0.97 (0.10) & 0.43 (0.06) & 0.59 (0.06) & 0.90 (0.14) & 0.33 (0.06) & 0.47 (0.06) \\
ARIMA & 0.71 & 0.50 & 0.59 & 0.71 & 0.25 & 0.37 & 0.83 & 0.21 & 0.33 & 0.83 & 0.15 & 0.25 \\ 
robARIMA & 1.00 & 0.80 & \textbf{0.89} & 0.90 & 0.90 & \textbf{0.90} & 0.94 & 0.62 & 0.75 & 0.88 & 0.21 & 0.33 \\ 
AR & 0.50 & 0.50 & 0.50 & 0.42 & 0.40 & 0.41 & 0.48 & 0.58 & 0.53 & 0.53 & 0.59 & 0.56 \\
GBRT & 0.40 & 0.40 & 0.40 & 0.50 & 0.50 & 0.50 & 0.46 & 0.58 & 0.52 & 0.55 & 0.65 & 0.60 \\
OCSVM & 0.05 & 0.10 & 0.07 & 0.10 & 0.15 & 0.12 & 0.13 & 0.21 & 0.15 & 0.18 & 0.26 & 0.21 \\
$\Delta$OCSVM & 0.60 & 0.60 & 0.60 & 0.55 & 0.55 & 0.55 & 0.60 & 0.75 & 0.66 & 0.55 & 0.65 & 0.60 \\
   \hline
\end{tabular}}}

\resizebox{1\textwidth}{!}{
\subfloat[Trend outliers]{
\begin{tabular}{rllllllllllll}
  \hline
 & & 5\% & & & 10\% & & & 15\% & & & 20\% & \\
 & Precision & Recall & F1 & Precision & Recall & F1 & Precision & Recall & F1 & Precision & Recall & F1 \\ 
  \hline
$\text{robLSTM}$ & 0.25 (0.00) & 0.90 (0.00) & 0.39 (0.00) & 0.18 (0.04) & 0.53 (0.13) & 0.27 (0.05) & 0.45 (0.05) & 0.70 (0.21) & 0.54 (0.13) & 0.00 (0.00) & 0.00 (0.00) & 0.00 (0.00) \\
LSTM & 0.72 (0.20) & 0.81 (0.11) & 0.75 (0.13) & 0.43 (0.29) & 0.32 (0.27) & 0.36 (0.28) & 0.79 (0.11) & 0.29 (0.13) & 0.42 (0.15) & 0.30 (0.38) & 0.03 (0.04) & 0.05 (0.07) \\
ARIMA & 0.50 & 0.10 & 0.17 & 0.67 & 0.10 & 0.17 & 0.33 & 0.04 & 0.07 & 0.33 & 0.03 & 0.05 \\
robARIMA & 0.75 & 0.90 & \textbf{0.82} & 0.33 & 0.10 & 0.15 & 0.50 & 0.04 & 0.08 & 0.50 & 0.03 & 0.06 \\ 
AR & 0.20 & 0.20 & 0.20 & 0.42 & 0.40 & 0.41 & 0.31 & 0.38 & 0.34 & 0.37 & 0.41 & 0.39 \\
GBRT & 0.50 & 0.50 & 0.50 & 0.55 & 0.55 & 0.55 & 0.66 & 0.83 & \textbf{0.74}  & 0.60 & 0.71 & \textbf{0.65} \\
OCSVM & 0.05 & 0.10 & 0.07 & 0.10 & 0.15 & 0.12 & 0.13 & 0.21 & 0.15 & 0.18 & 0.26 & 0.21 \\
$\Delta$OCSVM & 0.00 & 0.00 & 0.00 & 0.85 & 0.85 & \textbf{0.85} & 0.53 & 0.67 & 0.59 & 0.50 & 0.59 & 0.54 \\
   \hline
\end{tabular}}}
\label{tab:outlier_detection}
\end{table}

Overall, the results show that robLSTM gives a reliable detection rule for global and seasonal outliers, where it is the best or among the best methods and where, in contrast to the standard LSTM, its performance hardly deteriorates with increasing proportion of outliers. For contextual outliers it is competitive with the best methods. For pattern outliers which persist over longer periods, other methods are preferable. 

\section{Conclusion}
\label{sec:conc}

In this paper we showed that standard LSTM forecasts are not robust to outliers, and that this is due to three channels: the unbounded squared loss, the propagation of an outlier through the input windows, 
%of the following predictions
and the non-robust standardization of the series before the training. We proposed a robust version of the LSTM, robLSTM, which addresses these three channels by a median/MAD standardization, the Huber loss and an iterative cleaning of the series based on the predictions of the model itself. All three components are simple and cheap, and the whole procedure requires only about 40\% more computation time than a standard LSTM.

In the simulations robLSTM performed practically as the standard LSTM on clean data, was robust to additive outliers also when they occurred directly before the forecast origin, and was better than robust ARIMA models when the data were nonstationary. The real data example confirmed these findings and showed that the same robustification can be applied without changes to GRU and TCN models, whose robust versions kept under contamination the accuracy they had on clean data. Finally, the prediction errors of robLSTM gave a reliable rule for the detection of point outliers. We therefore recommend the use of the robust versions when additive outliers are to be expected in the training data or in the inputs of the forecasts. For data with heavy-tailed innovations but without outliers, or with frequent level shifts, the standard models may be preferable, as the cleaning then removes genuine information.

Besides the configurations studied in Section~\ref{sec:hyperparameter_sensitivity}, we considered several further variants. Using the bounded Tukey's biweight loss did not increase the robustness in the simulations, and since its gradient vanishes for large errors, the training was very sensitive to the initialization of the weights. A local scale estimate of the prediction errors based on a sliding window did not improve the results in any of the settings, and neither did a reinitialization of the weights between the cleaning steps, which also increased the training time considerably. Without the L1 and L2 regularization, finally, the models overfitted clearly and gave considerably worse forecasts.

Several questions remain open. The cleaning is designed for isolated additive outliers and treats the first observations after a level shift as outliers, which caused the poor one-step-ahead forecasts at some origins in Section~\ref{sec:gefcom}. A simple remedy could be to stop the cleaning when several consecutive observations are flagged with the same sign, but this needs further investigation. The same holds for pattern outliers, for which the detection rule was not competitive. In this paper all models were trained for one-step-ahead prediction and the multi-step forecasts were obtained recursively. It would also be of interest to study the robustification for models which are trained directly for a fixed forecast horizon, for multivariate time series, and for further architectures such as Transformer based models. Finally, let us mention that theoretical properties of the procedure, such as its influence function or breakdown point, are still unknown.

The methods of this paper are implemented in the R package \texttt{robDeepTS}, available at \url{https://github.com/mikasip/robDeepTS}, which contains robust versions of the LSTM, GRU and TCN models and the outlier detection rule. The R code for the simulations and the real data example is available in the GitHub repository \url{https://github.com/mikasip/robustLSTM}.

\section*{Acknowledgments}
The work of  KN and ST was supported by the Research Council of Finland (grants 363261, 356484). The work of MS was supported by the Vilho, Yrjö and Kalle Väisälä foundation.  We also wish to acknowledge CSC – IT Center for Science, Finland, for computational resources.

\bibliographystyle{apalike}  
\bibliography{references}  

%\appendix

\end{document}